%% file: main.tex
\documentclass[10pt]{article}
\input{commands}
\usepackage{etoc}
\title{One-Step Generalization in Continuous Flows\\for Categorical Data}

\author[1]{Manan Agarwal}
\author[2]{Jinwoo Kim}
\affiliation[1]{Carnegie Mellon University}
\affiliation[2]{KAIST}

\begin{document}
\vspace{1em}
\begin{abstract}
\input{abstract}
\end{abstract}
\maketitle

\etocdepthtag.toc{mtmain}
\input{intro}
\input{related}
\input{background}

\input{algo}
\input{results}
\input{conc}

\bibliographystyle{unsrtnat}
\bibliography{main}

\input{app}

\end{document}

%% file: commands.tex
\usepackage{bofflab}

\definecolor{titleteal}{HTML}{F4F6F6}
\tcbset{bofflab-title/.style={
  bofflab-common,
  colback=fig1teal!4!white,
  boxrule=0pt,
  frame hidden,
  left=0.5cm,right=0.5cm,top=0.5cm,bottom=0.5cm
}}

\usepackage{microtype}
\usepackage{parskip}

\usepackage{booktabs}
\usepackage{caption}
\usepackage{multirow}
\usepackage{wrapfig}
\usepackage{makecell}
\usepackage{adjustbox}
\usepackage{fullpage}
\usepackage{ragged2e}
\usepackage{algorithm}
\usepackage{algorithmic}
\usepackage{listings}
\usepackage{subcaption}
\input{pseudocode_style}

\usepackage[dvipsnames]{xcolor}

\usepackage{amsmath}
\usepackage{amssymb}
\usepackage{mathtools}
\usepackage{amsthm}
\usepackage{cancel}
\usepackage{enumitem}

\DeclareMathOperator*{\argmax}{argmax}
\setlist[enumerate,1]{leftmargin=2em, itemsep=1em, parsep=0pt}
\setlist[itemize,1]{leftmargin=2em}

\usepackage[capitalize,noabbrev]{cleveref}
\usepackage{thmtools,thm-restate}
\crefformat{section}{Section~#2#1#3}
\crefformat{subsection}{Section~#2#1#3}
\crefformat{subsubsection}{Section~#2#1#3}
\crefformat{equation}{(#2#1#3)}
\crefrangeformat{equation}{(#3#1#4) to (#5#2#6)}
\crefmultiformat{equation}{(#2#1#3)}{ and (#2#1#3)}{, (#2#1#3)}{ and (#2#1#3)}
\crefname{appendix}{Appendix}{Appendices}
\Crefname{appendix}{Appendix}{Appendices}
\crefformat{appendix}{Appendix~#2#1#3}
\AddToHook{cmd/appendix/before}{%
\crefalias{section}{appendix}%
\crefalias{subsection}{appendix}%
\crefalias{subsubsection}{appendix}
}
\crefname{table}{Table}{Tables}
\crefname{figure}{Figure}{Figures}
\crefname{lemma}{Lemma}{Lemmas}
\crefname{proposition}{Proposition}{Propositions}
\crefname{assumption}{Assumption}{Assumptions}

\makeatletter
\def\thm@space@setup{%
  \thm@preskip=0.8em plus 0.2em minus 0.2em
  \thm@postskip=0.8em plus 0.2em minus 0.2em
}
\makeatother

\theoremstyle{plain}
\newtheorem{theorem}{Theorem}[section]
\newtheorem{proposition}[theorem]{Proposition}

\theoremstyle{definition}

\usepackage{pifont}
\usepackage{array}
\usepackage{xurl}

\newcommand{\E}{\mathbb{E}}

\newcolumntype{C}[1]{>{\centering\arraybackslash}p{#1}}
\newcolumntype{L}[1]{>{\raggedright\arraybackslash}p{#1}}

\usepackage[textsize=tiny]{todonotes}

\definecolor{d62728}{RGB}{214,39,40}
\definecolor{1f77b4}{RGB}{31,119,180}
\definecolor{9467bd}{RGB}{148,103,189}
\definecolor{FigNY}{HTML}{1a1a3e}    
\definecolor{FigSD}{HTML}{b0a8d0}    
\usepackage{colortbl}
\definecolor{pinegreen}{rgb}{0.0, 0.47, 0.44}
\definecolor{cornellred}{rgb}{0.7, 0.11, 0.11}
\definecolor{cadmiumgreen}{rgb}{0.0, 0.42, 0.24}
\definecolor{spirodiscoball}{rgb}{0.06, 0.75, 0.99}
\definecolor{blizzardblue}{rgb}{0.73, 0.96, 0.99}
\definecolor{aliceblue}{rgb}{0.91, 0.94, 0.97}
\definecolor{Red7}{rgb}{0.941, 0.243, 0.243}
\definecolor{Green7}{RGB}{55, 178, 77}
\definecolor{darkgray}{HTML}{555555}     

\definecolor{fig1grey}{HTML}{B0B0B0}        
\definecolor{fig1ochrelight}{HTML}{E5B07E}  
\definecolor{fig1ochre}{HTML}{C97B3A}       
\definecolor{fig1teal}{HTML}{1F4E4A}        

\definecolor{tealtint}{HTML}{E8EFEE}        
\definecolor{ochretint}{HTML}{FBF1E6}       
\definecolor{greytint}{HTML}{F2F2F2}

\colorlet{darkteal}{tealtint}
\colorlet{darkblue}{tealtint}

\newtcolorbox{tealbox}{%
    enhanced,
    colback=tealtint,
    colframe=tealtint,
    boxrule=0pt,
    arc=4pt,
    left=8pt, right=8pt, top=8pt, bottom=8pt,
    boxsep=0pt,
    before skip=4pt, after skip=4pt,
}

\newtcolorbox{baselinebox}{%
    enhanced,
    colback=greytint,
    colframe=fig1grey,
    boxrule=0.4pt,
    arc=3pt,
    left=8pt, right=8pt, top=6pt, bottom=6pt,
    boxsep=0pt,
}

\newtcolorbox{samplebox}[1]{
	enhanced,
	colback=fig1teal!5!white,
	colframe=black!60,
	boxrule=0.6pt,
	arc=6pt,
	left=4pt, right=4pt, top=4pt, bottom=4pt,
	boxsep=3pt,
	before upper={\noindent\textbf{\small #1}\par\smallskip},
}

\DeclareUnicodeCharacter{FFFD}{ }

\definecolor{DeepBerry}{RGB}{175, 25, 90}

\newcommand{\inner}[2]{\langle #1, #2 \rangle}
\newcommand{\softmax}{\operatorname{softmax}}

\newcommand{\flm}{\textsc{FLM}}
\newcommand{\flmd}{\textsc{FLM-D}$^\star$}
\newcommand{\flmx}{\textsc{FLM-X}$^\star$}

\makeatletter
\newcommand\wrapfill{\par
  \ifx\parshape\WF@fudgeparshape
    \nobreak
    \vskip-\baselineskip
    \vskip\c@WF@wrappedlines\baselineskip
    \allowbreak
    \WFclear
  \fi
}
\makeatother

%% file: pseudocode_style.tex
\definecolor{codekey}{HTML}{1F4E4A}   
\definecolor{codefunc}{HTML}{C97B3A}  
\definecolor{codecomment}{HTML}{888888} 
\definecolor{codeop}{HTML}{B0B0B0}    

\lstdefinelanguage{PythonFuncColor}{
  language=Python,
  keywordstyle=\color{codekey}\bfseries,
  commentstyle=\color{codecomment},
  stringstyle=\color{codefunc},
  showstringspaces=false,
  basicstyle=\ttfamily\small,
  literate=
    {+}{{\color{codeop}+ }}{1}
    {-}{{\color{codeop}- }}{1}
    {*}{{\color{codeop}* }}{1}
    {/}{{\color{codeop}/ }}{1}
    {sample_s_u_t}{{\color{codefunc}sample\_s\_u\_t}}{1}
    {randn_like}{{\color{codefunc}randn\_like}}{1}
    {random_mask}{{\color{codefunc}random\_mask}}{1}
    {one_hot}{{\color{codefunc}one\_hot}}{1}
    {argmax}{{\color{codefunc}argmax}}{1}
    {top_k}{{\color{codefunc}top\_k}}{1}
    {flowmap}{{\color{codefunc}flowmap}}{1}
    {randn}{{\color{codefunc}randn}}{1}
    {zeros}{{\color{codefunc}zeros}}{1}
    {ones}{{\color{codefunc}ones}}{1}
    {max}{{\color{codefunc}max}}{1}
    {sg}{{\color{codefunc}sg}}{1}
    {where}{{\color{codefunc}where}}{1}
}

%% file: abstract.tex
Flow matching regresses a velocity field onto a finite training set, and the minimizer of that objective transports noise exactly onto the training points. Trained models nonetheless generalize, and prior work has attributed this gap to three sources: the stochastic training target, the sampling dynamics, and the model. These explanations were developed on images, which lie near a low-dimensional, locally connected manifold. Flow matching has only recently been shown to be effective on categorical data such as text and protein sequences, which under a one-hot embedding lies on a finite set of isolated points, and it is unclear whether and why it generalizes there. We study this question on discrete supports such as permutations and bracket languages, analyzing flow matching along several key axes. We derive the optimal denoiser in closed form and show that the flow map it induces is a lookup table, sending every noise sample to one of the training points. A network regressed onto this optimal flow map still produces novel, valid samples in a \emph{single} step, without integrating an ODE, so neither the stochastic target nor the sampler accounts for its generalization. Finally, at matched architecture and compute, we show that flow matching stops memorizing at up to $10\times$ less data than masked diffusion and $100\times$ less than autoregression.

\vspace{1em}
\textbf{\sffamily\bfseries Code: }\url{https://github.com/MananAg007/flm_memorization}

%% file: intro.tex
\section{Introduction}
\label{sec:intro}

Flow matching~\citep{lipman2022flow, liu2022flow, albergo2023stochastic} has become a leading paradigm for generative modeling in continuous domains, underpinning state-of-the-art systems for image and video synthesis~\citep{rombach2022high, blackforestlabs2024flux1dev, polyak2024movie}. Discrete data such as language and protein sequences, on the other hand, has traditionally been modeled with autoregression~\citep{radford2019language, brown2020languagemodelsfewshotlearners} or discrete diffusion~\citep{austin2021structured, lou2023discrete, sahoo2024simple, nie2025large}. Only recently has continuous flow matching been shown to be effective in this domain, either by placing interpolants on the probability simplex~\citep{stark2024dirichlet, davis2024fisher, cheng2024categorical, williams2025simplex} or directly in Euclidean space~\citep{lee2025flowmaplm, agarwal2026posterior, roos2026categorical, potaptchik2026discrete, davis2026scaling, elf2026, deschenaux2026language, chen2026langflowcontinuousdiffusionrivals, yang2026continuousdiffusionscalescompetitively}. In every domain, however, the training objective regresses a velocity field against a finite dataset, so it is minimized by the velocity field of the \emph{empirical} distribution~\citep{bertrand2026closed} rather than of the distribution the data was drawn from. Integrating that field transports noise exactly onto the training points, so a model that attained the optimum would only ever generate training points~\citep{gu2023memorization}. In practice, models nonetheless generalize~\citep{kadkhodaie2024generalization, yoon2023diffusion, zhang2023emergence}, producing samples absent from their training data.

Prior work has attributed this gap to three sources. The first is the training target: the single-sample estimate of the optimal velocity adds gradient noise that keeps optimization from the empirical optimum~\citep{vastola2025generalization}. The second is the sampling dynamics: generalization arises at specific times along the sampling trajectory~\citep{bertrand2026closed}, trajectories largely avoid the regions where the model has memorized~\citep{kaiser2026diffusion}, and the model is queried at inference in regions it was not supervised on~\citep{song2025selective}. The third is the model, whose inductive biases favor a smoother field than the empirical one, for example by stitching together local patches of training images~\citep{kamb2024analytic, niedoba2024towards} or through geometry-adaptive harmonic bases~\citep{kadkhodaie2024generalization}. These explanations were developed on images, and categorical data offers a natural test of them for two reasons. First, it lacks the structure that the inductive biases above exploit. Natural images lie near a low-dimensional, locally connected manifold, where each image is surrounded by highly similar ones~\citep{pope2021intrinsic, loaiza2024deep}. Under a one-hot embedding, categorical data instead lies on a finite set of isolated points. The flow still evolves in a continuous space, but without this structure, it is unclear whether flow matching generalizes on categorical data, and if so, for the same reasons.

\begin{figure}[t]
    \centering
    \includegraphics[width=0.98\textwidth]{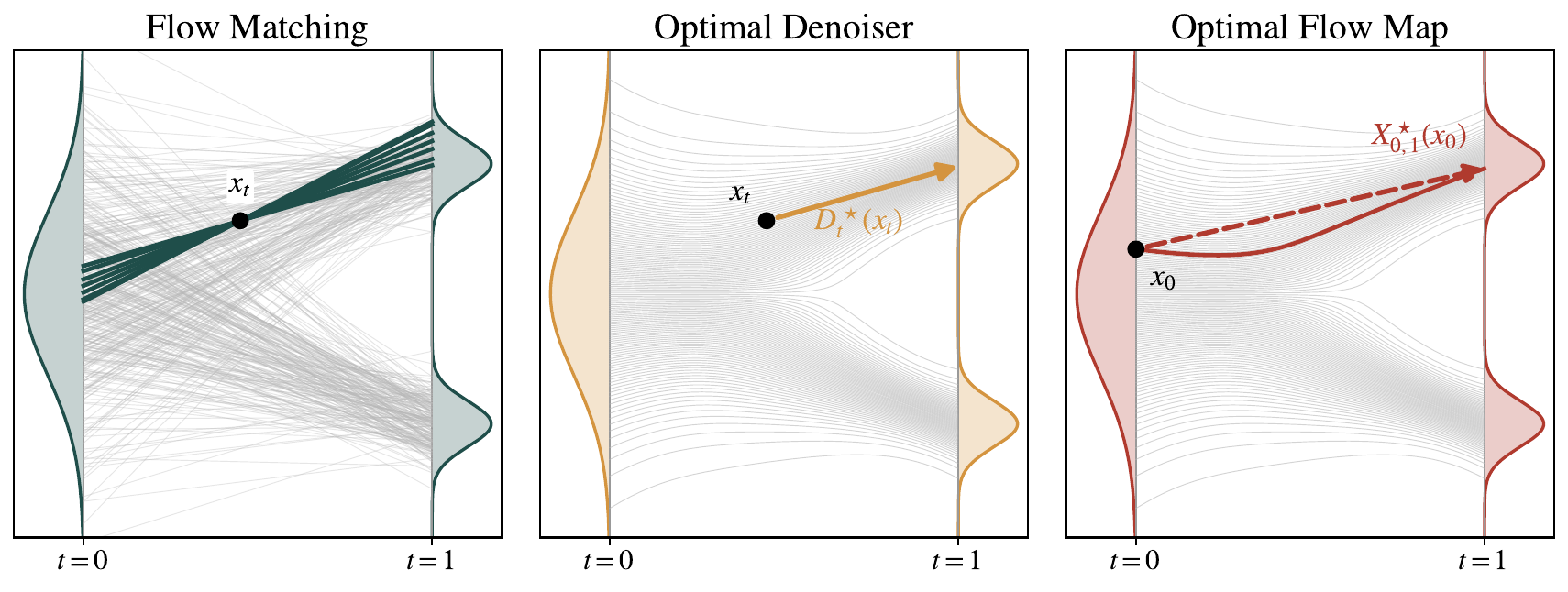}
    \caption{
    \textbf{Training targets.} \emph{Left:} Flow matching regresses onto a single sample $x_1$, so the target at a given $x_t$ is stochastic. \emph{Middle:} Regressing onto the optimal denoiser $D^\star_t(x_t)$ \cref{eq:closed_form_denoiser} instead averages over these samples and removes the stochasticity. \emph{Right:} The optimal flow map $X^\star_{0,1}(x_0)$ \cref{eq:flow_map_retrieval} jumps in a single step (dashed) to the endpoint of the probability flow ODE started at $x_0$ (solid).
    }
    \label{fig:training-targets}
    \vspace{-1em}
\end{figure}

Second, categorical data with a known support makes memorization directly observable. On images, a generated sample counts as a copy when it lies within a chosen distance of a training example under a pretrained embedding~\citep{somepalli2023diffusion, somepalli2023understanding, zhang2018unreasonable, pizzi2022self}, and generalization is read off a distributional score such as FID~\citep{heusel2017gans, kynkaanniemi2019improved}. Both are surrogates whose conclusions depend on the choice of embedding and threshold~\citep{stein2023exposing, jayasumana2024rethinking}. On supports such as permutations or well-nested bracket strings, validity and memorization are instead counted exactly, by whether a sample satisfies the constraint and whether it appears in the training set. Moreover, since the support is known, we can also measure coverage with an exact version of the birthday-paradox test~\citep{arora2017gans}.

Building on this, we first study memorization in flow matching along several axes, such as training-set size and sampling steps. We then test the explanations above by removing the stochastic target and the sampler in turn. Our main result is that flow matching generalizes even when both are removed. Starting from the closed-form denoiser~\citep{bertrand2026closed}, we integrate the probability flow ODE~\citep{song2020score} to obtain its flow map~\citep{boffi2025flowmapmatchingstochastic, geng2025mean, song2023consistency}, and show that this map is a lookup table: every noise sample is sent to one of the training points. A model that fits it exactly therefore memorizes. Yet, we find that a one-step network regressed onto it generalizes, producing valid samples absent from the training set in a \emph{single step}. Since it is trained on an exact target and never integrates an ODE, neither the target nor the sampler accounts for its generalization.

Finally, the same supports let us compare flow matching with autoregression and discrete diffusion, the paradigms traditionally used for categorical data, at matched architecture, parameter count, training compute and training set. Flow matching generalizes from the smallest training sets of the three, needing up to $10\times$ fewer sequences than masked diffusion and $100\times$ fewer than autoregression. We trace this ordering to implicit data augmentation~\citep{prabhudesai2026diffusion, ni2025diffusion, gao2025makes}. Autoregression sees each training sequence unchanged, masking turns it into exponentially many corrupted views, and Gaussian noise into infinitely many.

Our contributions are as follows:
\begin{enumerate}
    \item \textbf{Memorization on categorical data.} We study memorization and validity of flow matching across training-set size, training steps, sampling steps, model size and support size, on three distributions.
    \item \textbf{One-step generalization.} We show that a one-step model regressed onto the optimal flow map still generalizes, so neither the stochastic target nor the sampler is a necessary explanation.
     \item \textbf{Cross-paradigm comparison.} At matched architecture, parameters and training budget, flow matching stops memorizing at $100\times$ less data than autoregression and up to $10\times$ less than masked diffusion.
\end{enumerate}

%% file: related.tex
\newpage
\section{Related Work}
\label{sec:related}

\paragraph{Memorization in diffusion models.} Diffusion models reproduce training images when the training set is small or contains duplicates~\citep{somepalli2023diffusion, carlini2023extracting}. This memorization grows with model size~\citep{gu2023memorization, yoon2023diffusion} and gives way to generalization once the training set is large enough~\citep{kadkhodaie2024generalization, biroli2024dynamical}. Moreover, it sets in later in training as the training set grows~\citep{bonnaire2026diffusion}. These findings rely on surrogates, since a copy is detected by thresholding the distance to the nearest training image under a pretrained embedding~\citep{zhang2018unreasonable, pizzi2022self} and generalization is read off FID~\citep{heusel2017gans}. We instead count memorization and validity exactly, and estimate coverage from exact duplicates, as in the birthday-paradox test~\citep{arora2017gans}.

\paragraph{Sampler-based explanations.} \citet{bertrand2026closed} find that a model regressed onto the closed-form optimal velocity still generalizes, which rules out the variance of the single-sample target~\citep{vastola2025generalization} as a necessary cause. They instead attribute generalization to the sampling dynamics, arising at specific times along the trajectory. Other work finds that sampling trajectories avoid the regions where the model has memorized~\citep{kaiser2026diffusion}, or that the model is queried at inference in regions it was never trained on~\citep{song2025selective}. All of these explanations rely on integrating the learned dynamics over many steps. We therefore remove this integration entirely, and show that a network regressed onto the optimal flow map still generalizes in a \emph{single} step.

\paragraph{Continuous flows for categorical data.} Flow matching has been extended to categorical data in two ways, placing interpolants either on the probability simplex~\citep{stark2024dirichlet, davis2024fisher, cheng2024categorical, williams2025simplex} or in Euclidean space, over learned embeddings~\citep{dieleman2022continuous, deschenaux2026language} or one-hot encodings~\citep{roos2026categorical, lee2025flowmaplm}. These models now rival discrete diffusion in language modeling~\citep{chen2026langflowcontinuousdiffusionrivals, yang2026continuousdiffusionscalescompetitively, davis2026scaling, potaptchik2026discrete} and structured reasoning~\citep{helbling2026flowreasoningmodelsturning, suleymanzade2026thinking, agarwal2026posterior}, and have been scaled to billions of parameters~\citep{chavan2026large, abdessaied2026towards}. Furthermore, they can be distilled into flow maps that generate samples in a single step~\citep{lee2025flowmaplm, agarwal2026posterior}. These works, however, evaluate sample quality and speed, whereas we study when such models memorize their training data, and how this compares with autoregression and masked diffusion.

\paragraph{One-step generative models.} GANs generate in a single step through adversarial training~\citep{goodfellow2014generative}. More recently, consistency models map every point on a trajectory to its endpoint, and are trained by distilling a pretrained diffusion model or enforcing self-consistency along the flow~\citep{song2023consistency, kim2024consistency}. Flow maps generalize this to jumps between any two times, so the same model can sample in one or several steps, and are learned by self-distillation or the average velocity~\citep{boffi2025flowmapmatchingstochastic, boffi2025build, frans2024one, geng2025mean, sabour2025align}, including on categorical data~\citep{lee2025flowmaplm, roos2026categorical}. Closest to our setting, rectified flow~\citep{liu2022flow} retrains on noise-sample pairs obtained by integrating a learned velocity. Our targets instead integrate the optimal flow of the training set, so the one-step target is an exact lookup of training points. We do not propose this as a generative model, but as an intervention to study generalization.

\paragraph{Data-constrained language modeling.} Autoregressive models gain little from repeating data beyond a few epochs~\citep{muennighoff2023scaling}, whereas masked diffusion keeps improving for up to a hundred epochs and overtakes autoregression~\citep{prabhudesai2026diffusion}. \citet{ni2025diffusion} call masked diffusion models \emph{super data learners}, attributing this to any-order modeling, denser compute and the augmentation of masking, while \citet{gao2025makes} identify random input masking as the key factor and recover similar gains in autoregression through stochastic regularization. These comparisons, however, are limited to discrete paradigms and measure validation loss or accuracy. We place continuous flow matching beside both in a unified comparison at matched compute, and measure memorization on distributions with known supports.

%% file: background.tex
\section{Background}
\label{sec:background}

In this section, we introduce the three paradigms we compare on categorical data: autoregression, masked diffusion and flow matching. Let $\mathcal{V}$ denote a vocabulary with $|\mathcal{V}|=V$, and let $y\in\mathcal{V}^L$ be a sequence of length $L$. For flow language models, we identify $y$ with its one-hot encoding $x\in\{0,1\}^{L\times V}$, whose $\ell$-th row $x[\ell]$ is the basis vector of the $\ell$-th token, and decode back by the position-wise argmax, $g(x)=(\arg\max x[1],\ldots,\arg\max x[L])$.

\paragraph{Autoregressive Models.} Autoregressive models represent the data distribution through a left-to-right factorization, $p(y)=p(y_1)\,p(y_2\mid y_1)\cdots p(y_L\mid y_{<L})$, and learn the conditional distribution of each token given its preceding context~\citep{jordan1986attractor, elman1990finding, bengio2003neural}. Generation proceeds sequentially, sampling one token at a time conditioned on the previously generated ones.

\paragraph{Masked Diffusion Models.} Masked diffusion models (MDMs)~\citep{austin2021structured, lou2023discrete, sahoo2024simple} are the leading discrete alternative to autoregression. They extend the vocabulary with an extra \texttt{[MASK]} token, and corrupt a clean sequence $y$ into $y_t$ by masking each token independently with probability $1-\alpha(t)$, for a decreasing schedule $\alpha$. A network $p_\theta$ predicts the clean token at every masked position, and is trained by cross-entropy over these positions,
\begin{equation}
\label{eq:bg:mdm_loss}
    \mathcal{L}_{\mathrm{MDM}}(p_\theta) = -\mathbb{E}_t\Big[w(t)\sum_{\ell=1}^{L}\mathbf{1}\big[y_{t,\ell}=\texttt{[MASK]}\big]\log p_\theta(y_\ell\mid y_t)\Big],
\end{equation}
where $w(t)>0$ is a weighting function. Since each position is either kept or masked, a sequence of length $L$ has only $2^L$ corrupted versions, so masking exposes the model to finitely many views of each training sequence~\citep{ni2025diffusion}. At inference, MDMs start from a fully masked sequence and unmask tokens over $S$ steps, sampling each newly unmasked token from $p_\theta$.

\paragraph{Flow Matching.} Flow matching~\citep{lipman2022flow, liu2022flow, albergo2023stochastic} learns a time-dependent velocity field to transport samples from a simple source distribution, here Gaussian noise, to the data distribution. We sample a data point $x_1\sim p_1$ on $\mathbb{R}^d$ and noise $x_0\sim\mathcal{N}(0,I)$ of matching shape, and construct the linear interpolant,
\begin{equation}
\label{eq:bg:interpolant}
    I_t := (1-t)\,x_0 + t\,x_1, \qquad t\in[0,1].
\end{equation}
This interpolant admits a deterministic probability flow ODE defined by a velocity $b:[0,1]\times\mathbb{R}^{d}\to\mathbb{R}^{d}$,
\begin{equation}
\label{eq:bg:ode}
    \dot{x}_t = b_t(x_t), \qquad b_t(x) = \mathbb{E}[\dot{I}_t \mid I_t = x] = \mathbb{E}[x_1 - x_0 \mid I_t = x],
\end{equation}
whose solution transports samples from the source distribution to the data distribution~\citep{lipman2022flow, liu2022flow, albergo2023stochastic}. In practice, $b_t$ is parameterized by a neural network, and sampling requires numerical integration of the probability flow ODE. Equivalently, one may learn the denoiser $D_t(x)=\mathbb{E}[x_1\mid I_t=x]$~\citep{karras2022elucidating}, from which the velocity is recovered by
\begin{equation}
\label{eq:bg:denoiser}
    b_t(x) = \frac{D_t(x) - x}{1-t}.
\end{equation}
We work with the denoiser throughout. The flow map $X_{s,t}$ associated with $b_t$ is the solution operator that transports the state at time $s$ to the state at time $t$~\citep{boffi2025flowmapmatchingstochastic},
\begin{equation}
\label{eq:bg:flow_map}
    X_{s,t}(x_s) = x_t = x_s + \int_s^t b_\tau(x_\tau)\,\mathrm{d}\tau = x_s + (t-s)\,v_{s,t}(x_s),
\end{equation}
where $v_{s,t}$ is the average velocity between times $s$ and $t$~\citep{geng2025mean}. In the limit $s\to t$, the average velocity recovers the instantaneous velocity, $\lim_{s\to t}v_{s,t}(x)=b_t(x)$. A model of $X_{s,t}$ can jump between any two times in a single evaluation, and in particular $X_{0,1}$ carries a Gaussian sample to the endpoint of its trajectory in one step~\citep{song2023consistency, frans2024one, lee2025flowmaplm}.

\paragraph{Flow Language Models.} Flow language models (FLMs)~\citep{lee2025flowmaplm} apply this construction to sequences by taking $x_1$ to be the one-hot encoding of a clean sequence, so that $\mathbb{R}^d=\mathbb{R}^{L\times V}$. Each row of the denoiser is then the posterior over the token at that position and lies on the probability simplex. An FLM therefore parameterizes the denoiser with a network $\hat D_t$ that outputs a softmax at each position, and trains it by cross-entropy against the clean sequence,
\begin{equation}
\label{eq:bg:flm_loss}
    \mathcal{L}_{\mathrm{CE}}(\hat D) = \int_0^1 \mathbb{E}\Big[-\sum_{\ell=1}^{L} \inner{x_1[\ell]}{\log \hat D_t(I_t)[\ell]}\Big]\,dt,
\end{equation}
whose minimizer is $D_t$~\citep{lee2025flowmaplm}. Samples are generated by integrating \cref{eq:bg:ode} from $x_0\sim\mathcal{N}(0,I)$ with the velocity $\hat b_t(x)=(\hat D_t(x)-x)/(1-t)$ over $S$ Euler steps, and decoding the endpoint with $g$.

%% file: algo.tex
\newpage
\section{Method}
\label{sec:algo}
In this section, we define our two objects of interest and describe how to train models for them. The idea is to remove the stochastic target and the sampler one at a time, which can be done exactly on a finite training set because the minimizer of the flow matching objective has a closed form. Regressing onto this minimizer, the optimal denoiser (\cref{sec:algo:denoiser}), removes the stochastic target, and is the discrete analogue of the closed-form regression of \citet{bertrand2026closed}. Our main object is the optimal flow map (\cref{sec:algo:flowmap}), the one-step map that the optimal denoiser induces, which removes the sampler as well. We show that this map is a lookup table of the training set, so a model that fits it exactly can only memorize.

\subsection{Optimal Denoiser}
\label{sec:algo:denoiser}

The flow matching loss regresses onto a single sample $x_1$, but its minimizer is the denoiser $D_t(x)=\E[x_1\mid I_t=x]$. On a finite training set this expectation is available in closed form, and we call it the \emph{optimal denoiser} $D^\star_t$: the posterior mean of the training points given the noisy input $x$, from which the velocity is recovered through \cref{eq:bg:denoiser}. Regressing onto $D^\star_t$ has the same minimizer as standard training, but without the gradient noise of the single-sample target~\citep{vastola2025generalization}. 

On one-hot data, it simplifies to a softmax over inner products with the training set.

\vspace{6pt}
\begin{tealbox}
	\begin{restatable}{proposition}{optden}\label{prop:optimal_denoiser}
        Let $\mathcal{D}$ consist of one-hot sequences and $\hat p_1$ be uniform on $\mathcal{D}$. Then the optimal denoiser admits the closed form
		\begin{align}
			\label{eq:closed_form_denoiser}
                D_t^\star(x)=\sum_{i=1}^{|\mathcal{D}|} \lambda_i(x,t)\,x^{(i)},
                \qquad
                \lambda_i(x,t) = \softmax_i\!\left(\tfrac{t}{(1-t)^2}\inner{x}{x^{(i)}}\right).
		\end{align}
	\end{restatable}
\end{tealbox}
\vspace{6pt}
The proof is in \cref{sec:app}. The inner product $\inner{x}{x^{(i)}}=\sum_\ell x[\ell, x^{(i)}_\ell]$ scores each training sequence by summing, position by position, the entry of the noisy input at that sequence's token. The weights $\lambda_i$ are then a posterior over which training point generated $x$, with $t/(1-t)^2$ acting as an inverse temperature. A single position makes this explicit.

\vspace{6pt}
\begin{tealbox}
	\begin{restatable}{corollary}{optdenone}\label{cor:optimal_denoiser_single}
        Let $L=1$, and let $\pi_v = |\{i : x^{(i)} = e_v\}|/|\mathcal{D}|$ be the frequency of token $v$ in $\mathcal{D}$. Then
		\begin{equation}
			\label{eq:denoiser_single}
            D_t^\star(x)_v = \softmax_v\!\left(\tfrac{t}{(1-t)^2}\,x_v + \log \pi_v\right).
		\end{equation}
	\end{restatable}
\end{tealbox}
\vspace{6pt}

The optimal denoiser is therefore Bayes' rule over the vocabulary, with the token frequency $\pi$ of the training set as the prior and a likelihood from the noisy input that sharpens as $t\to1$. For $L>1$, the same holds with $\pi$ over whole sequences in $\{1,\ldots,V\}^L$, placing equal mass on each training sequence.

\paragraph{Training and Inference.} We call an FLM regressed onto the optimal denoiser \flmd. It differs from an FLM in one substitution: the one-hot target $x_1$ in \cref{eq:bg:flm_loss} is replaced by $D^\star_t$,
\begin{equation}
\label{eq:flmd_loss}
    \mathcal{L}_{D^\star}(\hat D) = \int_0^1 \E\Big[-\sum_{\ell=1}^{L} \inner{D^\star_t(I_t)[\ell]}{\log \hat D_t(I_t)[\ell]}\Big]\,dt.
\end{equation}
Since $D^\star_t(I_t)$ is the expectation of $x_1$ given $I_t$, both losses have the same minimizer, but the soft target removes the variance of the single sample. In practice, we compute $D^\star_t(I_t)$ in closed form for each training input with a pass over the full training set. \flmd\ is then sampled exactly as an FLM, by integrating the probability flow ODE with the learned velocity $\hat b_t$. Therefore, any difference in generalization between FLM and \flmd\ comes from the stochastic target alone.

\newpage
\subsection{Optimal Flow Map}
\label{sec:algo:flowmap}
\flmd\ is still sampled by integrating the probability flow ODE. Next, we remove this step with the flow map of \cref{eq:bg:flow_map}, which carries a noise sample to the endpoint of its trajectory in a single evaluation. We define the \emph{optimal flow map} $X^\star_{0,1}$ as the flow map of the optimal denoiser. Since the optimal denoiser transports noise onto the empirical distribution, each trajectory should end at a training point, and the following proposition shows that this holds for any training set of distinct one-hot sequences.

\vspace{6pt}
\begin{tealbox}
\begin{restatable}{proposition}{optflowmap}\label{prop:optimal_flow_map}
Let $\mathcal{D}$ consist of distinct one-hot sequences, $\hat p_1$ be uniform on $\mathcal{D}$, and let $x_t$ solve the probability flow ODE induced by \cref{prop:optimal_denoiser},
\begin{equation}
\label{eq:closed_form_ttd}
    \dot{x}_t = \frac{D^\star_t(x_t) - x_t}{1-t}, \qquad X^\star_{0,1}(x_0) := \lim_{t\to1} x_t .
\end{equation}
If the limit exists and $i^\star(x_0) = \arg\max_i \langle X^\star_{0,1}(x_0), x^{(i)}\rangle$ is unique, then
\begin{equation}
\label{eq:flow_map_retrieval}
    X^\star_{0,1}(x_0) = x^{(i^\star(x_0))}.
\end{equation}
\end{restatable}
\end{tealbox}
\vspace{6pt}
We prove this in \cref{sec:app} and verify both assumptions numerically (\cref{tab:assumptions}). By \cref{eq:flow_map_retrieval}, the optimal flow map is a lookup table: it sends every noise sample to a training point, and so partitions the noise space into cells $C_i=\{x_0 : X^\star_{0,1}(x_0)=x^{(i)}\}$. This has two consequences.
\vspace{6pt}
\begin{tealbox}
	\begin{restatable}{corollary}{balanced}\label{cor:balanced}
        Under the assumptions of \cref{prop:optimal_flow_map} for almost every $x_0$, the optimal flow map pushes $\mathcal{N}(0,I)$ forward to $\hat p_1$. In particular, every cell has Gaussian measure $\gamma(C_i)=1/|\mathcal{D}|$.
	\end{restatable}
\end{tealbox}
\vspace{2pt}
\begin{tealbox}
	\begin{restatable}{corollary}{discontinuous}\label{cor:discontinuous}
        Under the same assumptions, if $|\mathcal{D}|\ge2$, no continuous function agrees with $X^\star_{0,1}$ almost everywhere. In particular, no Lipschitz network represents $X^\star_{0,1}$ exactly.
	\end{restatable}
\end{tealbox}
\vspace{6pt}
\Cref{cor:balanced} says that the lookup is balanced, so a model that fits $X^\star_{0,1}$ exactly reproduces the empirical distribution, unlike, for example, the nearest-neighbour assignment $\arg\max_i\inner{x_0}{x^{(i)}}$, whose cells have unequal mass in general. \Cref{cor:discontinuous} says that it is discontinuous, so a network, being continuous, can only approximate it. We investigate whether a network that approximates this lookup also generalizes, and if so why, in \cref{sec:results:closed_form}.

\begin{wrapfigure}[10]{r}{0.40\textwidth}
  \vspace{-1em}
  \centering
  \begin{minipage}{0.40\textwidth}
    \refstepcounter{algorithm}
    \hrule height 0.8pt
    \vspace{2pt}
    \noindent\textbf{Algorithm~\thealgorithm} \flmx.
    \label{alg:flm_x}
    \vspace{2pt}
    \hrule height 0.4pt
    \vspace{0.4em}
    \footnotesize
    \input{pseudocode_flm_x}
    \vspace{0.4em}
    \hrule height 0.8pt
  \end{minipage}
  \vspace{-0.5em}
\end{wrapfigure}
\paragraph{Training and Inference.} We call a one-step network $\hat X$ regressed onto the optimal flow map \flmx\ (\cref{alg:flm_x}). For each fresh noise sample $x_0$, we integrate \cref{eq:closed_form_ttd} against the full training set with $N$ Euler steps, and take the training point with the largest inner product with the endpoint as the target. The network is trained by cross-entropy,
\begin{equation}
\label{eq:flmx_loss}
    \mathcal{L}_{X^\star}(\hat X) = \E_{x_0}\Big[-\sum_{\ell=1}^{L} \inner{X^\star_{0,1}(x_0)[\ell]}{\log \hat X(x_0)[\ell]}\Big].
\end{equation}
At inference, \flmx\ generates in a single step: $x_0\sim\mathcal{N}(0,I)$ is passed through $\hat X$ once and decoded with $g$.

\paragraph{Closed-form.} While the optimal flow map is generally intractable, we derive it for palindromes when the training set is the whole support (\cref{prop:palindrome}). Specifically, each mirror pair $(\ell, L+1-\ell)$ takes the token that its two rows of noise jointly favor, $\arg\max_v\big(x_0[\ell,v]+x_0[L+1-\ell,v]\big)$. As a result, neighbouring cells of this map hold sequences that differ in a single mirror pair, so nearby noise maps to similar sequences.

%% file: pseudocode_flm_x.tex
\begin{lstlisting}[language=PythonFuncColor, escapechar=`]
x = x_0 = randn(L, V)
for t in arange(N) / N:
    v = (D_star(x, t) - x) / (1 - t)
    x = x + v / N
target = closest_training_point(x)
loss = CE(X_hat(x_0), target)

# inference: one forward pass
return argmax(X_hat(randn(L, V)))
\end{lstlisting}

%% file: results.tex
\newpage
\section{Experiments}
\label{sec:results}

Our experiments study flow matching on categorical data in three steps. First, \cref{sec:results:threshold} tracks memorization along several axes, including sampling steps, model size and support size. Next, \cref{sec:results:closed_form} progressively removes components of flow matching to identify which are necessary for generalization. We start with the stochastic target, as in \citet{bertrand2026closed}, and then remove the sampling dynamics, and find that the model still generalizes, so neither is necessary. Finally, \cref{sec:results:paradigms} places flow matching beside autoregression and masked diffusion, and asks how the three paradigms compare.

\paragraph{Setup.} 
\begin{wrapfigure}[38]{r}{0.40\textwidth}
    \vspace{-1.5em}
    \centering
    \includegraphics[width=\linewidth]{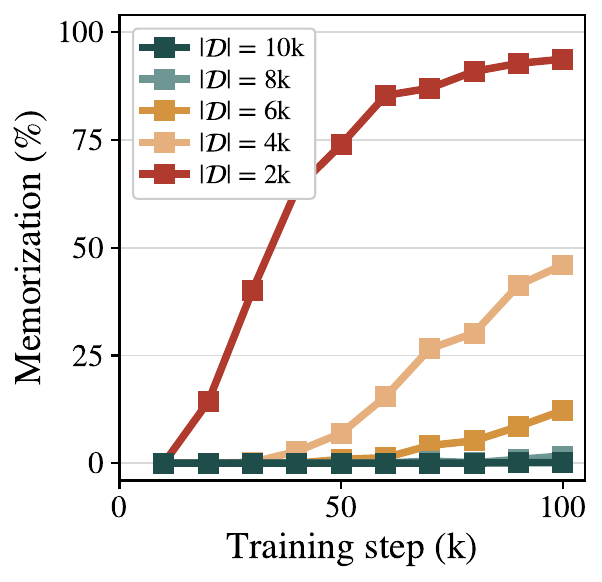}
    \caption{
        \textbf{Delayed memorization.}
        Memorization over training for FLM on palindrome ($L=16$). Validity is close to $100\%$ at every checkpoint.
    }
    \label{fig:training-steps}
    \vspace{2.2em}
    \includegraphics[width=\linewidth]{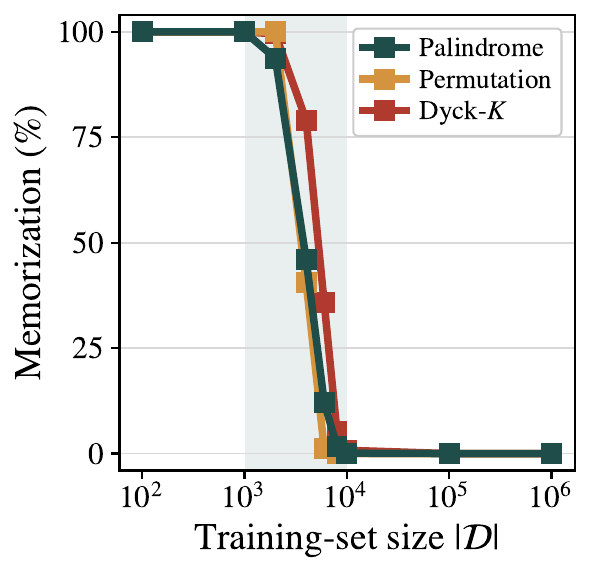}
\caption{
    \textbf{Transition window.} Final memorization against $|\mathcal{D}|$ on all three distributions. Shading marks the window between memorization and generalization.
}
    \label{fig:dataset-sweep}
    \vspace{-1.0em}
\end{wrapfigure}
Unless stated otherwise, every model is a diffusion transformer~\citep{peebles2023scalable} with $8$ blocks and width $512$, trained with batch size $1{,}024$ for $100$k steps on palindromes, permutations and Dyck words of length $16$. Full hyperparameters are in \cref{sec:app:hparams}.

\paragraph{Distributions and metrics.} 

We use three distributions whose set of valid sequences $\mathcal{S} \subseteq \{1, \ldots, V\}^L$ is known and easy to check~\citep{hewitt2020rnns, allen2023physics, deletang2022neural}: palindromes, permutations, and Dyck words with $K$ bracket types (\cref{sec:app:distribution}). We draw the training set $\mathcal{D}$ uniformly from $\mathcal{S}$, so every generated sample is either memorized ($x \in \mathcal{D}$), novel ($x \in \mathcal{S} \setminus \mathcal{D}$) or invalid ($x \notin \mathcal{S}$). For a set $\mathcal{G}$ of generated samples, we report the fraction that is valid and the fraction of valid samples that are memorized,
\begin{equation}
\label{eq:metrics}
    \mathrm{val}(\mathcal{G}) = \frac{|\mathcal{G} \cap \mathcal{S}|}{|\mathcal{G}|}, \qquad
    \mathrm{mem}(\mathcal{G}) = \frac{|\mathcal{G} \cap \mathcal{D}|}{|\mathcal{G} \cap \mathcal{S}|},
\end{equation}
with memorization normalized as $(\mathrm{mem}-|\mathcal{D}|/|\mathcal{S}|)/(1-|\mathcal{D}|/|\mathcal{S}|)$ and clipped at $0$, so that uniform sampling from $\mathcal{S}$ scores $0$ and sampling only training points scores $1$. A model that generalizes has high validity and low memorization.

\subsection{Memorization in Flow Matching}
\label{sec:results:threshold}

Memorization in flow matching has been studied on continuous data~\citep{gu2023memorization, yoon2023diffusion, kadkhodaie2024generalization}, but our synthetic distributions let us study it in much finer detail. In this section, we ask which factors affect generalization, and compare our findings with those on continuous data. We start with the two most important axes: the number of training steps and the size of the training set.

\paragraph{Training steps.} 

At adequate training-set sizes, the model first generalizes and only begins to memorize as training continues (\cref{fig:training-steps}). The smaller the training set, the sooner this happens: at $|\mathcal{D}|=2{,}000$ memorization appears within $20$k steps, at $6{,}000$ only after about $60$k, and larger training sets memorize more and more slowly. Beyond a critical training-set size, the model no longer memorizes within our training budget and keeps generalizing throughout, as observed on images~\citep{yoon2023diffusion}. Interestingly, on Dyck words, validity also dips before memorization sets in, revealing an intermediate phase where the model neither generalizes nor memorizes (\cref{fig:training-steps-dyck-validity}).

\paragraph{Training-set size.} 
\begin{wraptable}[40]{r}{0.45\textwidth}
    \centering
    \small
    \setlength{\tabcolsep}{4pt}
    \begin{tabular}{r rrrrrr}
        \toprule
        & \multicolumn{6}{c}{Training-set size $|\mathcal{D}|$} \\
        \cmidrule(lr){2-7}
        $S$ & 1000 & 2000 & 4000 & 6000 & 8000 & 10000 \\
        \midrule
        8    & 99.5  & 67.5 & 22.5 & 4.6  & 0.4 & 0.0 \\
        16   & 99.9  & 85.9 & 33.6 & 7.8  & 0.7 & 0.0 \\
        32   & 100.0 & 91.3 & 39.4 & 10.5 & 1.4 & 0.0 \\
        64   & 100.0 & 93.0 & 44.2 & 11.7 & 1.5 & 0.0 \\
        \rowcolor{darkteal}
        128  & 100.0 & 93.7 & 46.0 & 12.2 & 1.7 & 0.1 \\
        256  & 100.0 & 94.0 & 47.4 & 12.5 & 1.8 & 0.1 \\
        512  & 100.0 & 94.1 & 47.6 & 12.4 & 1.8 & 0.1 \\
        \bottomrule
    \end{tabular}
\caption{
    \textbf{Finer sampling memorizes more.} Memorization (\%) with $S$ sampling steps. Validity stays close to $100\%$ (\cref{tab:sampling-steps-validity}). Highlighted rows in \cref{tab:sampling-steps,tab:model-size,tab:support-size} are the defaults.
}
    \label{tab:sampling-steps}
    \vspace{1em}
    \begin{tabular}{r rrrrrr}
        \toprule
        & \multicolumn{6}{c}{Training-set size $|\mathcal{D}|$} \\
        \cmidrule(lr){2-7}
        & 1000 & 2000 & 4000 & 6000 & 8000 & 10000 \\
        \midrule
        \multicolumn{7}{l}{\emph{Depth (width $512$)}} \\
        4  & 100.0 & 93.6 & 20.7 & 0.3  & 0.0 & 0.0 \\
        \rowcolor{darkteal}
        8  & 100.0 & 93.7 & 46.0 & 12.2 & 1.7 & 0.1 \\
        16 & 100.0 & 100.0 & 97.1 & 45.3 & 9.1 & 1.3 \\
        \midrule
        \multicolumn{7}{l}{\emph{Width (depth $8$)}} \\
        256  & 99.7  & 79.2 & 14.7 & 1.0 & 0.0 & 0.0 \\
        \rowcolor{darkteal}
        512  & 100.0 & 93.7 & 46.0 & 12.2 & 1.7 & 0.1 \\
        1024 & 100.0 & 95.7 & 58.2 & 22.9 & 7.0 & 1.4 \\
        \bottomrule
    \end{tabular}
\caption{
    \textbf{Depth memorizes more than width.} Final memorization (\%) varying depth (top) and width (bottom), despite depth adding fewer parameters.
}
    \label{tab:model-size}
    \vspace{1em}
    \begin{tabular}{r rrrrrr}
        \toprule
        & \multicolumn{6}{c}{Training-set size $|\mathcal{D}|$} \\
        \cmidrule(lr){2-7}
        $L$ & 1000 & 2000 & 4000 & 6000 & 8000 & 10000 \\
        \midrule
        12 & 99.5  & 88.1 & 55.1 & 34.7 & 15.5 & 2.6 \\
        14 & 99.9  & 91.0 & 50.0 & 28.3 & 6.2  & 1.3 \\
        \rowcolor{darkteal}
        16 & 100.0 & 93.7 & 46.0 & 12.2 & 1.7  & 0.1 \\
        18 & 100.0 & 93.6 & 48.2 & 13.9 & 2.1  & 0.4 \\
        20 & 100.0 & 95.2 & 44.5 & 5.2  & 0.4  & 0.1 \\
        \bottomrule
    \end{tabular}
    \caption{
        \textbf{Support size.} Final memorization (\%) at palindrome length $L$, so $|\mathcal{S}|=16^{L/2}$.
    }
    \label{tab:support-size}
    \vspace{-1.0em}
\end{wraptable}
We sweep $|\mathcal{D}|$ from $10^2$ to $10^6$ on each distribution (\cref{fig:dataset-sweep}). The model memorizes at $|\mathcal{D}|\le10^3$ and generalizes at $|\mathcal{D}|\ge10^4$, so the transition happens within a narrow window of training-set sizes, as on images~\citep{yoon2023diffusion, kadkhodaie2024generalization, biroli2024dynamical}. Interestingly, this window is the same for all three distributions, despite their different constraints. Beyond it, even training ten times longer does not lead to memorization (\cref{tab:extended-training}). We study the remaining axes within this \emph{transition window}, and ask how each factor shifts it.

\paragraph{Sampling steps.} Inside the window, the model memorizes more as the number of sampling steps grows, while outside it the step count makes no difference (\cref{tab:sampling-steps}). A similar monotonic relation has been proven for masked diffusion~\citep{luo2026characterizing}. For flow matching, we apply the Euler analysis of~\citet{li2026theoretical} to one-hot data and show that the margin a sample needs to decode exactly to a training sequence falls as $1/S^2$ (\cref{prop:sampling_steps}). To the best of our knowledge, this trend has not been reported on images, where it is hard to isolate because fewer steps likely also degrade sample quality. On our distributions, validity stays close to $100\%$ across step counts (\cref{tab:sampling-steps-validity}).

\paragraph{Model size.} Larger models memorize more and move the transition window to larger training sets (\cref{tab:model-size}), as observed on images~\citep{gu2023memorization, yoon2023diffusion} and in language~\citep{tirumala2022memorization, pham2026language}. Interestingly, depth matters more than width. At $|\mathcal{D}|=4{,}000$, doubling the depth of our diffusion transformer raises memorization to $97\%$, against $58\%$ when doubling its width, even though doubling the width gives twice as many parameters. \citet{park2021provable} show that depth lets a network memorize far more points per parameter, both in theory and in supervised classifiers. We find that the same holds for flow matching with a diffusion transformer.

\paragraph{Support size.} We grow the support by varying the palindrome length from $L=12$ to $20$, which increases the number of valid sequences by five orders of magnitude (\cref{tab:support-size}). Longer sequences tend to memorize less, similar to higher-dimensional images~\citep{gu2023memorization}. The effect is, however, small, much like the shared transition window of our three distributions despite their different constraints.

\vspace{1em}
\wrapfill
\begin{tealbox}
    \textbf{Takeaways.}
    \vspace{0.5em}
    \begin{itemize}[leftmargin=*, itemsep=0pt, topsep=2pt]
        \item The switch from memorization to generalization happens within a narrow window of training-set sizes, which does not change significantly across distributions and support sizes.
        \item Inside the window, more sampling steps increase memorization, even at near-perfect validity.
        \item Larger models memorize more, and depth has a larger effect than width, despite fewer parameters.
    \end{itemize}
\end{tealbox}

\newpage
\subsection{One-Step Generalization}
\label{sec:results:closed_form}

\Cref{sec:results:threshold} showed that flow matching generalizes once the training set is large enough. We now ask what this generalization depends on. Two of the explanations from the introduction, the stochastic training target and the sampling dynamics, can be removed directly with the exact targets of \cref{sec:algo}. \flmd\ regresses onto the optimal denoiser and so removes the stochastic target, and \flmx\ regresses onto the optimal flow map and removes the sampler as well. If either component were necessary for generalization, the corresponding model should memorize where \flm\ generalizes. Since both targets are computed against the full training set at every step, we use a smaller sequence length of $10$ throughout this section.

\begin{wrapfigure}[40]{r}{0.50\textwidth}
    \vspace{-1.0em}
    \centering
    {\footnotesize
    \setlength{\tabcolsep}{3pt}
    \begin{tabular}{l rrrr rrrr}
        \toprule
        & \multicolumn{4}{c}{Validity} & \multicolumn{4}{c}{Memorization} \\
        \cmidrule(lr){2-5} \cmidrule(lr){6-9}
        $|\mathcal{D}|$ & $10^2$ & $10^3$ & $10^4$ & $10^5$ & $10^2$ & $10^3$ & $10^4$ & $10^5$ \\
        \midrule
        \multicolumn{9}{l}{\emph{Palindrome} ($L=10$)} \\
        \flm  & 100.0 & 100.0 & 100.0 & 100.0 & 100.0 & 96.9 & 6.7 & 0.6 \\
        \flmd & 100.0 & 100.0 & 100.0 & 100.0 & 100.0 & 98.9 & 29.9 & 0.5 \\
        \rowcolor{darkteal}
        \flmx & 97.8 & 93.8 & 83.5 & 90.6 & 98.2 & 87.5 & 7.5 & 0.8 \\
        \midrule
        \multicolumn{9}{l}{\emph{Permutation} ($v=10$)} \\
        \flm  & 100.0 & 100.0 & 100.0 & 100.0 & 100.0 & 99.9 & 1.5 & 0.0 \\
        \flmd & 100.0 & 100.0 & 100.0 & 100.0 & 100.0 & 100.0 & 8.8 & 0.0 \\
        \rowcolor{darkteal}
        \flmx & 96.1 & 81.3 & 22.9 & 11.8 & 99.9 & 99.9 & 34.4 & 0.6 \\
        \midrule
        \multicolumn{9}{l}{\emph{Dyck-$K$} ($L=10$, $K=8$)} \\
        \flm  & 100.0 & 100.0 & 99.5 & 100.0 & 100.0 & 99.6 & 17.3 & 0.0 \\
        \flmd & 100.0 & 100.0 & 99.6 & 99.9 & 100.0 & 100.0 & 46.3 & 0.0 \\
        \rowcolor{darkteal}
        \flmx & 94.9 & 80.4 & 30.9 & 39.6 & 99.5 & 98.7 & 41.7 & 0.0 \\
        \bottomrule
    \end{tabular}}
\captionof{table}{
    \textbf{Exact targets still generalize.} Final validity and memorization (\%). \flmd\ removes the stochastic target, and the highlighted \flmx\ also removes the sampler. All three generalize by $|\mathcal{D}|=10^5$.
}
    \label{tab:cf-permutation}
    \vspace{1.5em}
    \includegraphics[width=\linewidth]{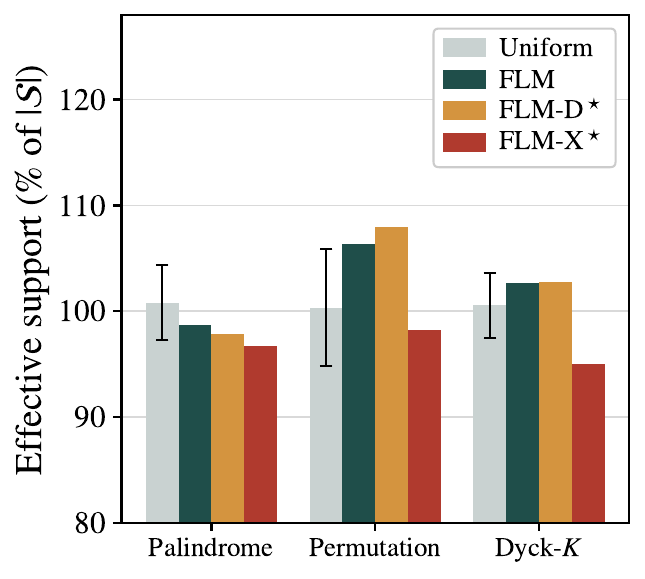}
\captionof{figure}{
    \textbf{Samples cover the support.} Effective support of $10^5$ valid samples as a percentage of $|\mathcal{S}|$ at $|\mathcal{D}|=10^5$. All three models come close to uniform sampling from $\mathcal{S}$ (\cref{tab:coverage}).
}
    \label{fig:coverage}
    \vspace{-1em}
\end{wrapfigure}
\paragraph{Exact targets.} All three models memorize at $|\mathcal{D}|\le10^3$ and generalize by $10^5$ (\cref{tab:cf-permutation}). Removing the stochastic target shifts the transition slightly, as \flmd\ memorizes more than \flm\ at $|\mathcal{D}|=10^4$ on every distribution. The stochastic target thus delays memorization, as argued by \citet{vastola2025generalization}, but is not necessary for generalization, in line with \citet{bertrand2026closed} on images. More strikingly, \flmx\ also generalizes, despite having neither a stochastic target nor a sampler.

\paragraph{Mechanism.} We train the same network on three other mappings from noise to data (\cref{tab:mappings}). A hashed mapping, which assigns training points by the sign pattern of the noise, and a shuffled mapping, which permutes the training points of the flow map, are learned poorly, with a loss similar to that of a uniform prediction. A nearest-neighbour mapping, which sends each noise sample to its closest training point, is learned well. In terms of epiplexity~\citep{finzi2026entropy}, the flow map carries the most learnable structure, closely followed by the nearest-neighbour mapping. In these two, neighbouring cells hold similar sequences (\cref{tab:neighbouring-cells}), and we posit that this property makes them learnable. We hypothesize that \flmx\ generalizes because, unable to fit its target at large $|\mathcal{D}|$, it falls back to the simpler flow map of the full support (e.g., \cref{prop:palindrome} for palindromes). We confirm this on all three distributions in \cref{tab:full-support}.

\paragraph{Coverage.} Low memorization and high validity do not by themselves show that a model generalizes, since it could concentrate on a small set of novel sequences. We therefore estimate the effective support of each model from the number of duplicate pairs among $10^5$ valid samples, as in the birthday-paradox test~\citep{arora2017gans} (\cref{fig:coverage}). Unlike on images, where duplicates must be judged approximately, here they are exact. \flm\ and \flmd\ match uniform sampling from $\mathcal{S}$ on all three distributions, and \flmx\ comes close, covering $95\%$ to $98\%$ of the support rather than collapsing onto a few sequences.

\newpage
\begin{wrapfigure}[20]{r}{0.40\textwidth}
    \centering
    \includegraphics[width=\linewidth]{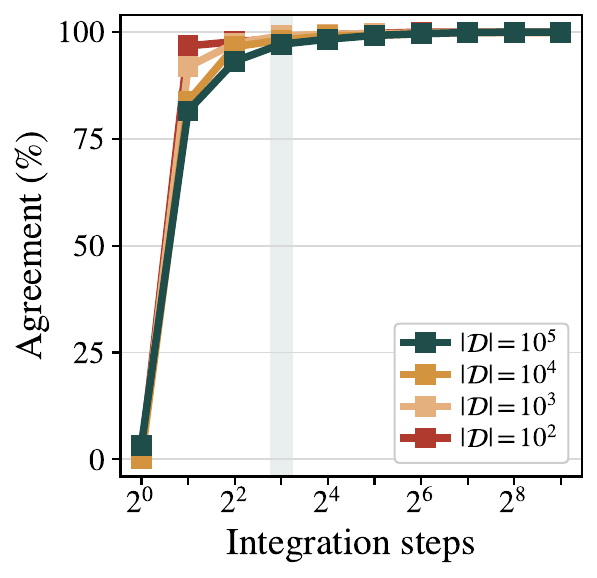}
    \caption{
    \textbf{Eight steps suffice.} Fraction of noise samples whose target matches the $N=1{,}024$ reference on palindromes. The band marks $N=8$, used in training. Full numbers are in \cref{tab:integration-steps}.
    }
    \label{fig:integration-steps}
\end{wrapfigure}
\paragraph{Integration steps.} Computing $X^\star_{0,1}$ for fresh noise at every training step requires integrating \cref{eq:closed_form_ttd} against the full training set with $N$ Euler steps, so its cost grows with both $|\mathcal{D}|$ and $N$. We choose $N$ by comparing targets with a reference at $N=1{,}024$ (\cref{fig:integration-steps}). With $N=1$, every noise sample is sent to the data mean, so the targets almost never agree, whereas $N=8$ agrees on at least $95\%$ of noise samples at every $|\mathcal{D}|$. Training on targets with larger $N$ also leaves validity and memorization largely unchanged (Table~\ref{tab:target-steps}). We therefore use $N=8$ throughout, and do not run \flmx\ at $|\mathcal{D}|=10^6$, where the targets become too costly to compute.


\paragraph{Low validity.} \flmx\ generates each sample in a single forward pass, which is typically harder than generating over many steps. On palindromes it keeps high validity at every training-set size, but on permutations and Dyck words its validity falls as $|\mathcal{D}|$ grows (\cref{tab:cf-permutation}), likely because their global constraints are harder to satisfy in one pass. Even so, \flmx\ stays far above chance, and most invalid samples are a single token away from a valid sequence (\cref{tab:violations,fig:samples}). A similar gap between one-step and multi-step generation appears for flow map language models on Sudoku~\citep{lee2025flowmaplm}.

\vspace{2em}
\wrapfill
\begin{tealbox}
    \textbf{Takeaways.}
    \vspace{0.5em}
\begin{itemize}[leftmargin=*, itemsep=0pt, topsep=2pt]
    \item While the stochastic target delays memorization slightly, it is not necessary for generalization.
    \item Similarly, the sampler is not necessary for generalization. A model trained on the optimal flow map still generalizes, covering 95\% to 98\% of the support.
    \item Structured mappings such as the flow map and nearest neighbour are learnable, while unstructured ones are not. Unable to fit its own target, \flmx\ instead learns the flow map of the full support.
\end{itemize}
\end{tealbox}
\vspace{1em}

\subsection{Comparison Across Paradigms}
\label{sec:results:paradigms}

Autoregression and discrete diffusion are the paradigms traditionally used for categorical data, and in data-constrained settings discrete diffusion has been found to generalize better than autoregression~\citep{prabhudesai2026diffusion, ni2025diffusion, gao2025makes}. Studying flow matching on categorical data lets us place it alongside these paradigms and ask where it falls. Therefore, we train autoregressive (AR)~\citep{radford2019language}, masked diffusion (MDLM)~\citep{sahoo2024simple} and flow matching (FLM)~\citep{lee2025flowmaplm} models with the same backbone, parameter count and training steps, and study their generalization as we vary the size of the training set.

\begin{figure}[!htpb]
    \centering
    \includegraphics[width=0.98\textwidth]{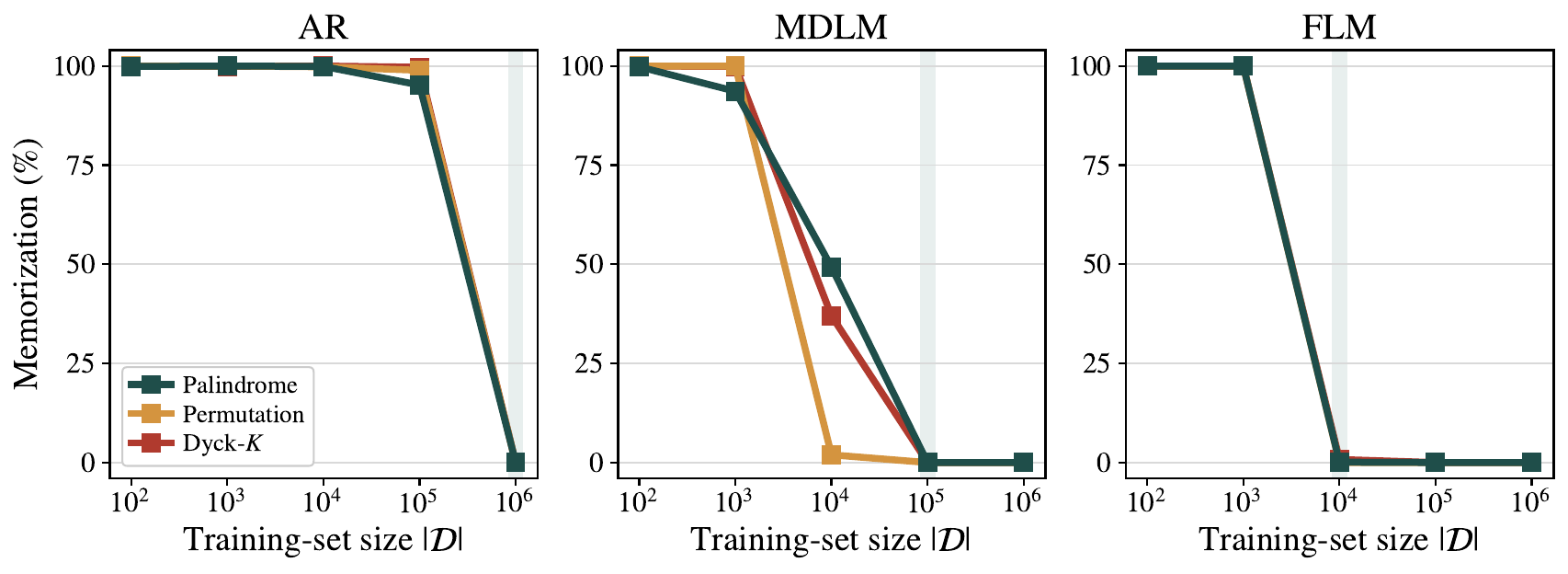}
\caption{
    \textbf{Flow matching generalizes first.} Final memorization against $|\mathcal{D}|$ for autoregressive (AR), masked diffusion (MDLM) and flow matching (FLM) models at fixed architecture, parameter count and training steps. FLM stops memorizing at $100\times$ smaller training sets than AR, and $10\times$ smaller than MDLM on palindromes and Dyck words. Full numbers are reported in \cref{tab:paradigm-full}.
}
    \label{fig:paradigm-sweep}
    \vspace{-1em}
\end{figure}

\paragraph{Which paradigm generalizes first?} All three paradigms memorize at $|\mathcal{D}|\le10^3$ and generalize once the training set is large enough, but they get there at different sizes (\cref{fig:paradigm-sweep}). Flow matching stops memorizing by $|\mathcal{D}|=10^4$ on every distribution, masked diffusion by $10^5$, and autoregression only by $10^6$. The MDLM threshold does not change with its sampler or number of sampling steps (\cref{tab:mdlm-samplers}). Flow matching therefore has a $100\times$ lower threshold than autoregression on all three distributions, and a $10\times$ lower one than masked diffusion on palindromes and Dyck words, while the two are similar on permutations. The ordering of masked diffusion and autoregression matches prior findings in data-constrained settings~\citep{prabhudesai2026diffusion, ni2025diffusion}, and our results extend this comparison to flow matching. When we count only samples that are both valid and novel, flow matching still leads on every distribution (\cref{tab:palindromes}).

\paragraph{Corruption as data augmentation.} Prior work attributes the data efficiency of masked diffusion over autoregression to implicit data augmentation, since random masking exposes the model to many corrupted views of each training sequence~\citep{prabhudesai2026diffusion, ni2025diffusion, gao2025makes}. By comparison, Gaussian noise provides infinitely many such views. Moreover, under flow matching, the training-set optimum has a training loss much closer to that of the full-support optimum (\cref{fig:memorization-gain}). Finally, we test the augmentation hypothesis directly, by removing it from flow matching, which should raise its threshold, and adding it to autoregression, which should lower it.

\begin{wraptable}[16]{r}{0.46\textwidth}
    \vspace{-1.4em}
    \centering
    \small
    \setlength{\tabcolsep}{6pt}
    \begin{tabular}{l cc}
        \toprule
        $M$ & Validity & Memorization \\
        \midrule
        1                    & 100.0 & 100.0 \\
        64                   & 100.0 & 99.5 \\
        \rowcolor{darkteal}
        $\infty$ (standard)             & 100.0 & 46.0 \\
        \bottomrule
    \end{tabular}
    \caption{\textbf{Fixed noise.} Final validity and memorization (\%) for \flm\ with $M$ fixed noise vectors.}
    \label{tab:fixed-noise-main}
    \vspace{1em}
    \setlength{\tabcolsep}{4pt}
    \begin{tabular}{lcccc}
        \toprule
        & \multicolumn{2}{c}{Validity} & \multicolumn{2}{c}{Memorization} \\
        \cmidrule(lr){2-3} \cmidrule(lr){4-5}
        $|\mathcal{D}|$ & $10^4$ & $10^5$ & $10^4$ & $10^5$ \\
        \midrule
        none             & 100.0 & 100.0 & 99.9 & 95.2 \\
        dropout $0.3$    & 100.0 & 100.0 & 100.0 & 73.7 \\
        \rowcolor{darkteal}
        dropout $0.5$    & 99.7  & 100.0 & 99.6 & 0.0 \\
        \bottomrule
    \end{tabular}
    \caption{\textbf{Token dropout.} Final validity and memorization (\%) for AR on palindromes ($L=16$).}
    \label{tab:token-dropout}
    \vspace{-1em}
\end{wraptable}
\paragraph{Fixed noise.} We first restrict flow matching to finitely many noise samples, training and sampling \flm\ with only $M$ fixed noise vectors per training sequence, on palindromes at $|\mathcal{D}|=4{,}000$ (\cref{tab:fixed-noise-main}). With up to $M=64$, nearly every sample is a training sequence, just like autoregression, because the model learns a lookup from each stored vector to its sequence. Drawing fresh noise at every step rules out such a lookup and lowers memorization. We report the full sweep over $M$ in \cref{tab:fixed-noise}.

\paragraph{Token dropout.} We then add augmentation to autoregression, masking a fraction of input tokens during training as in~\citet{gao2025makes} (\cref{tab:token-dropout}). Interestingly, at a ratio of $0.5$, memorization at $|\mathcal{D}|=10^5$ drops from $95\%$ to $0\%$, while at $10^4$ the model still memorizes almost every sample. Further tuning of AR, including the learning rate, is in~\cref{sec:app:ar-tuning}.

\vspace{1em}
\begin{tealbox}
    \textbf{Takeaways.}
    \vspace{0.5em}
    \begin{itemize}[leftmargin=*, itemsep=0pt, topsep=2pt]
        \item At matched budget, flow matching stops memorizing at $100\times$ less data than autoregression on every distribution, and $10\times$ less than masked diffusion on palindromes and Dyck words.
        \item We link this ordering to implicit data augmentation. Fixing the noise makes flow matching memorize, and masking inputs reduces memorization in autoregression.
    \end{itemize}
\end{tealbox}

%% file: conc.tex
\newpage
\section{Conclusion}
\label{sec:conc}

We study when and why flow matching generalizes on categorical data, using distributions where memorization and validity can be measured exactly. Flow matching switches from memorization to generalization within a narrow window of training-set sizes that does not change significantly across distributions and support sizes, and inside this window, more sampling steps and deeper models memorize more. We derive the optimal denoiser and flow map in closed form, and show that a one-step model regressed onto the flow map, a lookup of training points, still generalizes, so neither the stochastic target nor the sampler is necessary. Finally, at matched architecture, parameters and training steps, flow matching stops memorizing at $100\times$ less data than autoregression and, on palindromes and Dyck words, $10\times$ less than masked diffusion.

\paragraph{Future work.} Studying flow matching on real data would show whether the generalization gap between paradigms persists at scale. Masked diffusion has been found to benefit more than autoregression from training for many epochs~\citep{prabhudesai2026diffusion, ni2025diffusion}, and a similar study of multi-epoch scaling could establish whether flow matching is the paradigm of choice in data-scarce regimes. Separately, the optimal denoiser and flow map provide exact regression targets without the variance of the single-sample target. \citet{xu2023stable} and \citet{de2024target} exploit lower-variance targets to improve score matching, and both objects could be used similarly for discrete domains.

\paragraph{Limitations.} Our experiments are conducted at a small scale on synthetic distributions, and whether the same trends hold on natural data requires a broader study. The one-step model also loses validity on distributions with global constraints, which limits how far its generalization can be pushed. Finally, a more theoretical analysis of the data augmentation effects in flow matching would be useful.

\section*{Reproducibility statement}
\Cref{sec:app} proves all theoretical results, including the closed forms of the optimal denoiser and flow map (\cref{prop:optimal_denoiser,prop:optimal_flow_map}), the flow map of palindromes (\cref{prop:palindrome}) and the effect of sampling steps (\cref{prop:sampling_steps}). \Cref{sec:app:setup} defines each distribution and its support size, and lists the architecture, optimizer, training schedule, sampling procedure and evaluation protocol for every experiment. \Cref{alg:flm_x} gives pseudocode for training and sampling \flmx. Code is available at \url{https://github.com/MananAg007/flm_memorization}.

%% file: app.tex
\newpage
\appendix
\etocdepthtag.toc{mtappendix}
\etocsettagdepth{mtmain}{subsection}
\etocsettagdepth{mtappendix}{subsection}
\etocsettocstyle{\section*{Contents}}{}
\tableofcontents
\newpage

\appendix
\section{Theoretical Details}
\label{sec:app}

\counterwithin{theorem}{subsection}
\counterwithin{proposition}{subsection}
\counterwithin{corollary}{subsection}
\renewcommand{\theHtheorem}{\theHsubsection.\arabic{theorem}}
\renewcommand{\theHproposition}{\theHsubsection.\arabic{theorem}}
\renewcommand{\theHcorollary}{\theHsubsection.\arabic{theorem}}

\subsection{Optimal Denoiser}
\label{app:optimal-denoiser}

In~\cref{sec:algo:denoiser} we claim that, on one-hot data, the optimal denoiser is a softmax over inner products with the training set. We restate and prove~\cref{prop:optimal_denoiser}.

\vspace{6pt}
\begin{tealbox}
\optden*
\end{tealbox}
\vspace{6pt}

\begin{proof}
We take as given the closed-form minimizer of the flow matching objective for the empirical distribution $\hat p_1$~\citep{karras2022elucidating, bertrand2026closed},
\begin{equation*}
    b_t^\star(x)=\sum_{i=1}^{|\mathcal{D}|} \lambda_i(x,t)\,\frac{x^{(i)}-x}{1-t},
    \qquad
    \lambda_i(x,t) = \softmax_i\!\left(-\frac{\|x-tx^{(i)}\|^2}{2(1-t)^2}\right).
\end{equation*}
The velocity and denoiser are related by $b_t^\star(x)=\bigl(D_t^\star(x)-x\bigr)/(1-t)$. Rearranging and substituting gives
\begin{equation*}
    D_t^\star(x) = x+(1-t)\,b_t^\star(x) = x+\sum_{i=1}^{|\mathcal{D}|} \lambda_i(x,t)\bigl(x^{(i)}-x\bigr) = \sum_{i=1}^{|\mathcal{D}|} \lambda_i(x,t)\,x^{(i)},
\end{equation*}
where the last equality uses $\sum_i\lambda_i(x,t)=1$. It remains to bring the weights into inner-product form. Expanding the square,
\begin{equation*}
    -\frac{\|x-tx^{(i)}\|^2}{2(1-t)^2} = -\frac{\|x\|^2}{2(1-t)^2} + \frac{t}{(1-t)^2}\inner{x}{x^{(i)}} - \frac{t^2\|x^{(i)}\|^2}{2(1-t)^2}.
\end{equation*}
A softmax is unchanged by any shift of its arguments that does not depend on $i$. The first term is such a shift, and since every one-hot sequence satisfies $\|x^{(i)}\|^2=L$, so is the third. Discarding both leaves
\begin{equation*}
    \lambda_i(x,t) = \softmax_i\!\left(\frac{t}{(1-t)^2}\inner{x}{x^{(i)}}\right),
\end{equation*}
which is~\cref{eq:closed_form_denoiser}.
\end{proof}

For a single position, the weights group by token, which gives~\cref{cor:optimal_denoiser_single}.

\vspace{6pt}
\begin{tealbox}
\optdenone*
\end{tealbox}
\vspace{6pt}

\begin{proof}
Write each training point as $x^{(i)}=e_{y_i}$ with $y_i\in\{1,\ldots,V\}$, and let $\beta=t/(1-t)^2$. Then $\inner{x}{x^{(i)}}=x_{y_i}$, so by~\cref{prop:optimal_denoiser},
\begin{equation*}
    \lambda_i \propto e^{\beta x_{y_i}}.
\end{equation*}
The $v$-th entry of $D^\star_t(x)$ collects the weight of every training point with token $v$. Writing $n_v=|\mathcal{D}|\,\pi_v$ for the number of such points,
\begin{equation*}
    D^\star_t(x)_v = \sum_{i:\,y_i=v}\lambda_i = \frac{n_v\,e^{\beta x_v}}{\sum_{u} n_u\,e^{\beta x_u}} = \frac{\pi_v\,e^{\beta x_v}}{\sum_{u}\pi_u\,e^{\beta x_u}}.
\end{equation*}
This is the softmax of $\beta x_v+\log\pi_v$, with $\log 0=-\infty$ for tokens absent from $\mathcal{D}$.
\end{proof}

\subsection{Optimal Flow Map}
\label{app:optimal-flow-map}

In~\cref{sec:algo:flowmap} we claim that the optimal flow map sends every noise sample to a training point. We restate and prove~\cref{prop:optimal_flow_map}.

\vspace{6pt}
\begin{tealbox}
\optflowmap*
\end{tealbox}
\vspace{6pt}

\begin{proof}
Throughout, we use two facts about distinct one-hot sequences. Every training point has $\|x^{(i)}\|^2=L$, and for $i\neq k$ the inner product $\inner{x^{(i)}}{x^{(k)}}$ counts the positions on which the two agree, so it is at most $L-1$.

\emph{Change of variables.} Let $s=t/(1-t)$, which maps $[0,1)$ onto $[0,\infty)$ with $ds/dt=1/(1-t)^2$, and rescale the state as
\begin{equation*}
    w(s)=\frac{x_t}{1-t}=(1+s)\,x_t.
\end{equation*}
Differentiating and substituting~\cref{eq:closed_form_ttd}, the two $x_t$ terms cancel,
\begin{equation*}
    \frac{dw}{ds}=(1-t)^2\left[\frac{\dot x_t}{1-t}+\frac{x_t}{(1-t)^2}\right]=D_t^\star(x_t).
\end{equation*}
Since $t/(1-t)^2=s(1+s)$ and $x_t=w/(1+s)$, the exponent in~\cref{eq:closed_form_denoiser} becomes $s\inner{w(s)}{x^{(i)}}$. The flow in the new variables is therefore
\begin{equation}
\label{eq:app:w_ode}
    \frac{dw}{ds}=\sum_{i=1}^{|\mathcal{D}|} \lambda_i(s)\,x^{(i)},
    \qquad
    \lambda_i(s)=\softmax_i\!\big(s\inner{w(s)}{x^{(i)}}\big),
    \qquad w(0)=x_0.
\end{equation}

\emph{The endpoint is an average of the denoiser.} Since $x_t=w(s)/(1+s)$, the endpoint is the long-run average of the velocity in~\cref{eq:app:w_ode},
\begin{equation}
\label{eq:app:cesaro}
    X^\star_{0,1}(x_0)=\lim_{s\to\infty}\frac{w(s)}{s}=\lim_{s\to\infty}\frac{1}{s}\int_0^s \frac{dw}{d\sigma}\,d\sigma,
\end{equation}
whenever either limit exists. The integrand lies in the convex hull of the training points, so the limit does too.

\emph{The posterior concentrates.} Let $z=X^\star_{0,1}(x_0)$, so that $w(s)/s\to z$. For any $i\neq j$, the gap between their logits grows quadratically in $s$,
\begin{equation*}
    s\inner{w(s)}{x^{(i)}-x^{(j)}}=s^2\Big(\inner{z}{x^{(i)}-x^{(j)}}+o(1)\Big).
\end{equation*}
If $i^\star=\argmax_i\inner{z}{x^{(i)}}$ is unique, every gap against $i^\star$ diverges, so $\lambda_{i^\star}(s)\to1$ and $dw/ds\to x^{(i^\star)}$. By~\cref{eq:app:cesaro}, the endpoint then satisfies the self-consistency condition
\begin{equation*}
    z=x^{(i^\star)},\qquad i^\star=\argmax_i\inner{z}{x^{(i)}}.
\end{equation*}

\emph{Its solutions are the training points.} Any solution equals some $x^{(k)}$ by the condition itself. Conversely, take $z=x^{(k)}$. By Cauchy--Schwarz and the equal norms,
\begin{equation*}
    \inner{x^{(k)}}{x^{(i)}}\le\|x^{(k)}\|\,\|x^{(i)}\|=L=\inner{x^{(k)}}{x^{(k)}},
\end{equation*}
with equality only if $x^{(i)}=x^{(k)}$, that is, $i=k$ by distinctness. So the maximizer is unique and every training point solves the condition. Hence the endpoint, whenever it exists with a unique maximizer, is one of the $x^{(i)}$.
\end{proof}

Since the flow transports the Gaussian onto the empirical distribution, the lookup is balanced. We restate and prove~\cref{cor:balanced}.

\vspace{6pt}
\begin{tealbox}
\balanced*
\end{tealbox}
\vspace{6pt}

\begin{proof}
For $t<1$, the velocity $b^\star_t$ is smooth in $x$ and grows at most linearly, so~\cref{eq:closed_form_ttd} has a unique solution $\Phi_t(x_0)$. Since $b^\star_t$ generates the probability path of the interpolant~\citep{albergo2023stochastic}, $\Phi_t$ transports the Gaussian onto the law of $I_t$,
\begin{equation*}
    \Phi_t\,\sharp\,\mathcal{N}(0,I)=p_t, \qquad p_t=\mathrm{Law}\big((1-t)x_0+t\,x_1\big),\quad x_1\sim\hat p_1.
\end{equation*}
We compute the limit of $p_t$ as $t\to1$ in two ways. By assumption, $\Phi_t(x_0)\to X^\star_{0,1}(x_0)$ for almost every $x_0$, so $p_t$ converges weakly to the law of $X^\star_{0,1}(x_0)$. On the other hand, $I_t\to x_1$ almost surely, so $p_t$ also converges weakly to $\hat p_1$. Weak limits are unique, so
\begin{equation*}
    X^\star_{0,1}\,\sharp\,\mathcal{N}(0,I)=\hat p_1.
\end{equation*}
Since the training points are distinct, each cell has measure $\gamma(C_i)=\hat p_1(\{x^{(i)}\})=1/|\mathcal{D}|$.
\end{proof}

A balanced lookup with more than one value cannot be continuous. We restate and prove~\cref{cor:discontinuous}.

\vspace{6pt}
\begin{tealbox}
\discontinuous*
\end{tealbox}
\vspace{6pt}

\begin{proof}
Suppose a continuous $g$ agrees with $X^\star_{0,1}$ on a set $E$ of full Gaussian measure. A set of full Gaussian measure is dense, and by~\cref{prop:optimal_flow_map} $X^\star_{0,1}$ takes values in the finite set $F=\{x^{(1)},\ldots,x^{(|\mathcal{D}|)}\}$. By continuity,
\begin{equation*}
    g\big(\mathbb{R}^{L\times V}\big)\subseteq\overline{g(E)}\subseteq F.
\end{equation*}
A continuous map from the connected space $\mathbb{R}^{L\times V}$ to a finite set is constant, so $g\equiv x^{(k)}$ for some $k$. Then $X^\star_{0,1}=x^{(k)}$ almost everywhere, which gives $\gamma(C_k)=1$ and contradicts $\gamma(C_k)=1/|\mathcal{D}|<1$ from~\cref{cor:balanced}. Since every Lipschitz function is continuous, no Lipschitz network represents $X^\star_{0,1}$ exactly.
\end{proof}

\subsection{Optimal Flow Map of Palindromes}
\label{app:palindrome}

In~\cref{sec:algo:flowmap} we claim that, when the training set is the whole support, the optimal flow map of palindromes has a closed form.

\vspace{6pt}
\begin{tealbox}
	\begin{restatable}{proposition}{optflowpal}\label{prop:palindrome}
        Let $\mathcal{D}$ be the set of all palindromes of even length $L$. Under the assumptions of~\cref{prop:optimal_flow_map}, each mirror pair takes the token that its two rows of noise jointly favor,
		\begin{equation}
			\label{eq:palindrome_flow_map}
            X^\star_{0,1}(x_0)[\ell]=X^\star_{0,1}(x_0)[L+1-\ell]=e_{v^\star},
            \qquad
            v^\star=\argmax_v\big(x_0[\ell,v]+x_0[L+1-\ell,v]\big).
		\end{equation}
        In particular, neighbouring cells of $X^\star_{0,1}$ hold palindromes that differ in a single mirror pair.
	\end{restatable}
\end{tealbox}
\vspace{6pt}

\begin{proof}
\emph{The flow factorizes over mirror pairs.} A palindrome is a free choice of one token for each mirror pair $B_k=\{k,L+1-k\}$, so the support is a product $\mathcal{S}=\prod_k\mathcal{S}_k$, and the uniform distribution on $\mathcal{S}$ is a product of uniform distributions. The inner product splits over the pairs,
\begin{equation*}
    \inner{x}{y}=\sum_{k=1}^{L/2}\inner{x_{B_k}}{y_{B_k}},
\end{equation*}
so by~\cref{prop:optimal_denoiser} the posterior factorizes, and the rows of $D^\star_t(x)$ in $B_k$ depend only on $x_{B_k}$. The flow~\cref{eq:closed_form_ttd} therefore splits into independent flows, one per mirror pair.

\emph{One pair reduces to a flow on $\mathbb{R}^V$.} Fix a pair $B$, whose valid assignments $y_v$ place token $v$ at both positions, and let $z=x[\ell]+x[L+1-\ell]\in\mathbb{R}^V$. Then $\inner{x_B}{y_v}=z_v$, so both rows of the denoiser equal $\softmax(\beta z)$ with $\beta=t/(1-t)^2$. Summing the flow over the two rows gives the closed equation
\begin{equation*}
    \dot z_t=\frac{2\,\softmax(\beta z_t)-z_t}{1-t}.
\end{equation*}

\emph{The order of the coordinates is preserved.} The right-hand side is smooth for $t<1$ and commutes with any permutation $P$ of the vocabulary, so $Pz_t$ is also a solution. If $z_{t_0,a}=z_{t_0,b}$ at some $t_0$ and $P$ swaps $a$ and $b$, then $z_t$ and $Pz_t$ agree at $t_0$ and hence for all $t<1$, so $z_{t,a}=z_{t,b}$ throughout. Since $z_0$ has distinct coordinates almost surely, they never cross, and $a=\argmax_v z_{0,v}$ satisfies
\begin{equation*}
    z_{t,a}>z_{t,v}\qquad\text{for all } v\neq a,\ t<1.
\end{equation*}

\emph{The pair ends at the initial argmax.} By~\cref{prop:optimal_flow_map}, the pair ends at some $y_c$, so $z_t\to 2e_c$. If $c\neq a$, passing to the limit in $z_{t,a}>z_{t,c}$ gives $0\ge2$, a contradiction. Hence $c=a$, which is~\cref{eq:palindrome_flow_map}.

\emph{Neighbouring cells.} Since each pair is decided by its own argmax, the cells of $X^\star_{0,1}$ are products of per-pair regions. Away from a set of measure zero, a boundary between two cells is a tie within a single pair, and crossing it changes the tokens of that pair only.
\end{proof}

\subsection{Sampling Steps and Memorization}
\label{app:sampling-steps}

In~\cref{sec:results:threshold} we find that, inside the transition window, memorization grows with the number of sampling steps $S$. Applying the Euler analysis of~\citet{li2026theoretical} to flow matching on one-hot data, we show that, with the optimal velocity, the margin a sample needs to decode exactly to a training sequence falls as $1/S^2$.

\vspace{6pt}
\begin{tealbox}
\begin{proposition}\label{prop:sampling_steps}
Sample with the optimal velocity $b^\star_t=(D^\star_t-x)/(1-t)$ and $S$ Euler steps on the grid $t_k=k/S$, and let $x$ be the state at $t=1-1/S$. Suppose that, with probability at least $1-\delta$, the squared margin of~\citet{li2026theoretical} between the closest and second closest of the scaled training points $t\,x^{(i)}$ is at least $u$. If
\begin{equation*}
    u>\frac{2}{S^2}\log\!\big(\sqrt2\,D_{\mathcal{D}}\,(|\mathcal{D}|-1)\big),
\end{equation*}
where $D_{\mathcal{D}}$ is the diameter of $\mathcal{D}$, then a fraction at least $1-\delta$ of the samples decode exactly to training sequences.
\end{proposition}
\end{tealbox}
\vspace{6pt}

\begin{proof}
\emph{The sample is the denoiser at the last grid point.} The last step has size $1/S=1-t$, so it cancels the current state,
\begin{equation*}
    x_1=x+\frac1S\cdot\frac{D^\star_t(x)-x}{1/S}=D^\star_t(x).
\end{equation*}
This is the case $\gamma\equiv0$ of~\citet{li2026theoretical}, where all error terms of their Theorem 2 vanish except the softmax term of the last step.

\emph{The denoiser concentrates on the closest training point.} By the proof of~\cref{prop:optimal_denoiser}, the weights are a softmax of $-\|x-t\,x^{(k)}\|^2/(2(1-t)^2)$, and $2(1-t)^2=2/S^2$. Let $x^{(i)}$ be the closest training point. On the event of the assumption, every other weight satisfies $\lambda_j\le\lambda_j/\lambda_i\le e^{-S^2u/2}$. Following~\citet[Lemma S3]{li2026theoretical},
\begin{equation*}
    \big\|x_1-x^{(i)}\big\|=\Big\|\sum_{j\neq i}\lambda_j\big(x^{(j)}-x^{(i)}\big)\Big\|\le D_{\mathcal{D}}\,(|\mathcal{D}|-1)\,e^{-S^2u/2}.
\end{equation*}

\emph{Close samples decode to the training point.} If a position $\ell$ of $x_1$ decodes to a token $u'$ other than $v=x^{(i)}_\ell$, then $x_1[\ell,u']\ge x_1[\ell,v]$, so its distance to $e_v$ is at least
\begin{equation*}
    \big\|x_1[\ell]-e_v\big\|^2\ \ge\ \big(1-x_1[\ell,v]\big)^2+x_1[\ell,v]^2\ \ge\ \tfrac12.
\end{equation*}
Any sample with $\|x_1-x^{(i)}\|<1/\sqrt2$ therefore decodes to exactly $x^{(i)}$.

\emph{Combining the two.} The condition on $u$ is equivalent to $D_{\mathcal{D}}(|\mathcal{D}|-1)e^{-S^2u/2}<1/\sqrt2$. On the event of the assumption, which has probability at least $1-\delta$, the sample therefore decodes to the training sequence $x^{(i)}$.
\end{proof}

With more steps, the sampler reads out the denoiser closer to $t=1$, where a smaller margin suffices for a sample to decode to a training sequence. Since $D_{\mathcal{D}}\le\sqrt{2L}$, this margin grows only logarithmically with $|\mathcal{D}|$. A trajectory that approaches a training point keeps a margin of order $2d_{\min}$, where $d_{\min}$ is the smallest Hamming distance in $\mathcal{D}$, so a moderate number of steps already suffices.

\section{Experimental Setup}
\label{sec:app:setup}
\label{sec:app:distribution}
\label{sec:app:hparams}

\paragraph{Backbone.} Every model is a diffusion transformer~\citep{peebles2023scalable} with $8$ blocks, width $512$, $8$ heads, learned positional embeddings and dropout $0.1$, following \citet{sahoo2024simple}, which gives about $29$M parameters, or $25$M for AR. The model-size sweep of \cref{tab:model-size} uses depths of $4$, $8$ and $16$ blocks at width $512$, and widths of $256$, $512$ and $1024$ at $8$ blocks. \flmx, MDLM and AR drop the time conditioning, and AR also uses causal attention.

\paragraph{Training.} All models use AdamW with learning rate $3\times10^{-4}$, $\beta=(0.9,0.999)$ and no weight decay, a constant schedule after $2{,}500$ warmup steps, gradient clipping at $1.0$, batch size $1{,}024$ on one GPU and bf16 precision, for $100$k steps. \flm, \flmd\ and MDLM draw time uniformly with antithetic sampling. We evaluate an exponential moving average of the weights with decay $0.9999$. The AR, MDLM and FLM models of \cref{fig:paradigm-sweep} share all these settings and differ only in the training objective.

\paragraph{Evaluation.} Unless stated otherwise, \flm\ and \flmd\ use $128$ Euler steps and \flmx\ a single forward pass. MDLM unmasks one uniformly chosen position per step over $L$ steps, and AR decodes ancestrally at temperature $1$. The flow models decode with a position-wise $\arg\max$, and MDLM and AR sample categorically. We compute validity and memorization on $1{,}024$ samples every $10$k steps, and report numbers at step $100$k unless stated otherwise.

\paragraph{Distributions.} Each distribution has a known support $\mathcal{S}$ and an exact validity check. We use sequences of length $16$ throughout, and length $10$ in \cref{sec:results:closed_form}.
\begin{itemize}
    \item \textbf{Palindromes.} Sequences of length $L$ over $V$ tokens that read the same forwards and backwards, so $|\mathcal{S}|=V^{L/2}$. A sequence is valid when every position matches its mirror. We use $V=16$ with $L=16$ ($|\mathcal{S}|\approx4.3{\times}10^9$) and $L=10$ ($1.05{\times}10^6$), and $L$ from $12$ to $20$ in the support-size sweep.
    \item \textbf{Permutations.} Orderings of $v$ symbols, one token per symbol, so $L=V=v$ and $|\mathcal{S}|=v!$. A sequence is valid when every symbol appears exactly once, a global constraint that no window of positions can check on its own. We use $v=16$ ($|\mathcal{S}|\approx2.1{\times}10^{13}$) and $v=10$ ($3.63{\times}10^6$).
    \item \textbf{Dyck words.} Well-nested bracket words with $p$ pairs over $K$ bracket types, so $L=2p$, $V=2K$ and $|\mathcal{S}|=\mathrm{Cat}(p)\,K^p$, where $\mathrm{Cat}(p)$ is the $p$-th Catalan number. A sequence is valid when every close matches the most recent open of its type. We use $K=8$ with $p=8$ ($|\mathcal{S}|\approx2.4{\times}10^{10}$) and $p=5$ ($1.38{\times}10^6$).
\end{itemize}

\Cref{fig:samples} shows examples of valid sequences from each distribution, generated by \flmx\ at $L=10$.

\paragraph{Summary.} \Cref{tab:hps} lists these settings for each distribution. All results use them unless stated otherwise.

\begin{table}[H]
\centering
\footnotesize
\setlength{\tabcolsep}{6pt}
\adjustbox{max width=\textwidth}{%
\begin{tabular}{l ccc}
\toprule
 & Palindrome & Permutation & Dyck \\
\midrule
\multicolumn{4}{l}{\textit{Distribution}} \\
Distribution parameter & $V=16$ & $v=16$ & $K=8$ \\Sequence length $L$   & 16 & 16 & 16 \\
Vocabulary $V$        & 16 & 16 & 16 \\
\midrule
\multicolumn{4}{l}{\textit{Architecture (DiT)}} \\
Hidden size           & \multicolumn{3}{c}{512} \\
adaLN cond.\ dim      & \multicolumn{3}{c}{128} \\
Blocks                & \multicolumn{3}{c}{8} \\
Attention heads       & \multicolumn{3}{c}{8} \\
FFN multiplier        & \multicolumn{3}{c}{4} \\
Dropout               & \multicolumn{3}{c}{0.1} \\
Positional embedding  & \multicolumn{3}{c}{Learned} \\
Parameters (approx.)  & \multicolumn{3}{c}{29M (25M for AR)} \\\midrule
\multicolumn{4}{l}{\textit{Optimization}} \\
Optimizer             & \multicolumn{3}{c}{AdamW ($\beta_1{=}0.9$, $\beta_2{=}0.999$, $\epsilon{=}10^{-8}$)} \\
Gradient clipping     & \multicolumn{3}{c}{$1.0$} \\
Schedule              & \multicolumn{3}{c}{Constant w/ linear warmup} \\
Warmup steps          & \multicolumn{3}{c}{$2\,500$} \\
Peak LR               & \multicolumn{3}{c}{$3{\times}10^{-4}$} \\
Total steps           & \multicolumn{3}{c}{$100\,000$} \\
Global batch size     & \multicolumn{3}{c}{$1\,024$ (one GPU)} \\
Time sampling         & \multicolumn{3}{c}{Uniform, antithetic} \\
Precision             & \multicolumn{3}{c}{bfloat16 mixed} \\
EMA decay             & \multicolumn{3}{c}{$0.9999$} \\
\midrule
\multicolumn{4}{l}{\textit{Inference}} \\
Solver                & \multicolumn{3}{c}{Euler} \\
Sampling steps $S$    & \multicolumn{3}{c}{128} \\
Samples per checkpoint & \multicolumn{3}{c}{$1\,024$} \\
\bottomrule
\end{tabular}%
}
\caption{\textbf{Hyperparameters.} Architecture, optimization and inference settings at sequence length $16$ on the three distributions, shared by all models unless stated otherwise.}
\label{tab:hps}
\end{table}

\newpage
\section{Memorization in Flow Matching}
\label{sec:app:additional}
\label{sec:app:full-results}
\label{sec:app:transition}
This section gives the details behind \cref{sec:results:threshold}. We first follow memorization over training, including an intermediate phase on Dyck words and a run ten times longer than our default budget. We then report the validity for the sweeps over sampling steps and model size, which stays close to $100\%$, so the changes in memorization of \cref{tab:sampling-steps,tab:model-size} are not caused by invalid samples.

\subsection{Training Steps}
\label{sec:app:training-steps}

\begin{figure}[H]
    \centering
    \includegraphics[width=\linewidth]{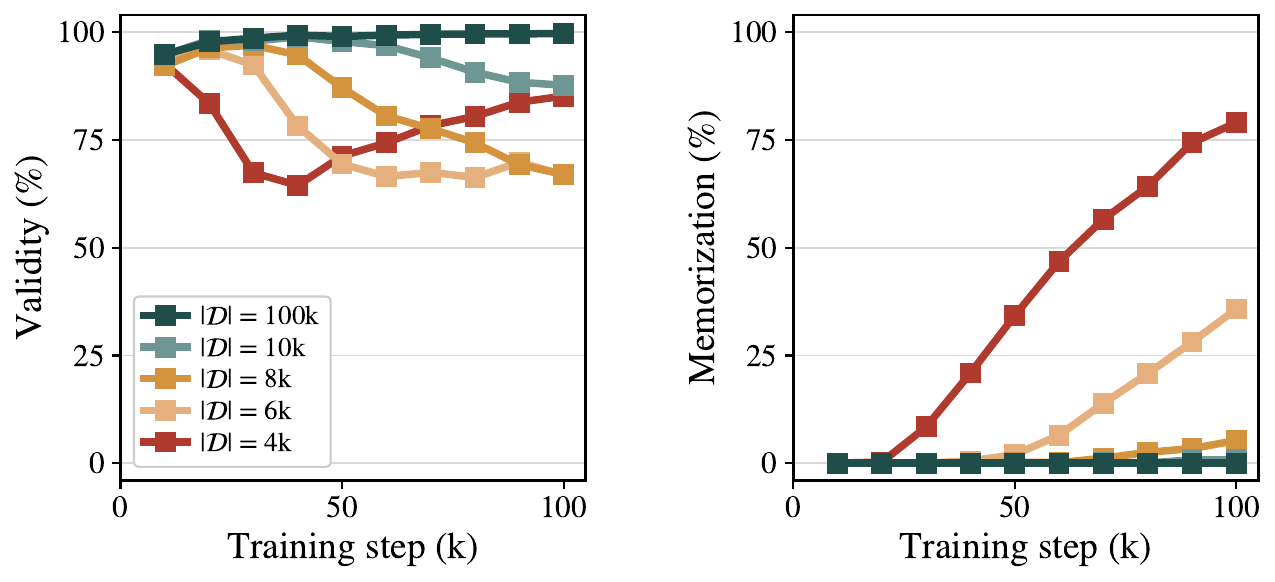}
    \caption{\textbf{Validity over training on Dyck.} Validity (left) and memorization (right, \%) of FLM on Dyck-$K$ ($L=16$) over $100$k training steps, for $|\mathcal{D}| \in \{4\text{k}, 6\text{k}, 8\text{k}, 10\text{k}, 100\text{k}\}$.}
    \label{fig:training-steps-dyck-validity}
    \vspace{-1em}
\end{figure}

\paragraph{Validity over training on Dyck.} Unlike on palindromes, training on Dyck words passes through three stages inside the transition window (\cref{fig:training-steps-dyck-validity}). The model first generalizes, then its validity drops while memorization stays near zero, and finally memorization rises and validity recovers as the model generates training points. Smaller training sets move through these stages faster, and at $|\mathcal{D}|=100$k validity never drops. The model thus seems to lose the generalizing solution before it finds the memorizing one.

\paragraph{Extended training.} Models past the transition window might only memorize later than our budget allows. We therefore train \flm\ on $|\mathcal{D}|=10^5$ palindromes for $1$M steps, ten times our default budget, and the model keeps generalizing throughout (\cref{tab:extended-training}). Beyond a critical training-set size, more training steps therefore do not lead to memorization.
\begin{table}[H]
    \centering
    \small
    \setlength{\tabcolsep}{8pt}
    \begin{tabular}{rcc}
        \toprule
        Steps & Validity & Memorization \\
        \midrule
        \rowcolor{darkteal}
        100k & 100.0 & 0.0 \\
        200k & 100.0 & 0.0 \\
        400k & 100.0 & 0.0 \\
        600k & 100.0 & 0.0 \\
        800k & 100.0 & 0.0 \\
        1M   & 100.0 & 0.0 \\
        \bottomrule
    \end{tabular}
    \caption{\textbf{Extended training.} Validity and memorization (\%) of \flm\ on $|\mathcal{D}|=10^5$ palindromes ($L=16$) trained for $1$M steps, evaluated on $1{,}024$ samples. Highlighted: our default budget.}
    \label{tab:extended-training}
\end{table}

\subsection{Sampling Steps and Model Size}
\label{sec:app:sampling-model-size}

\Cref{tab:sampling-steps,tab:model-size} in the main text report memorization only. Here we give the validity of the same runs, which stays close to $100\%$ throughout.

\paragraph{Sampling steps.} On images, fewer sampling steps typically also degrade sample quality, which makes their effect on memorization hard to isolate. On our distributions, validity stays above $93\%$ at every step count and reaches $100\%$ by $S=128$ (\cref{tab:sampling-steps-validity}).

\begin{table}[H]
    \centering
    \small
    \setlength{\tabcolsep}{4pt}
    \begin{tabular}{r rrrrrr}
        \toprule
        & \multicolumn{6}{c}{Training-set size $|\mathcal{D}|$} \\
        \cmidrule(lr){2-7}
        $S$ & 1000 & 2000 & 4000 & 6000 & 8000 & 10000 \\
        \midrule
        8    & 99.9  & 94.4  & 93.6  & 94.8  & 95.6  & 96.7 \\
        16   & 100.0 & 98.8  & 99.3  & 99.9  & 99.7  & 99.9 \\
        32   & 100.0 & 99.9  & 99.7  & 100.0 & 100.0 & 100.0 \\
        64   & 100.0 & 99.9  & 100.0 & 100.0 & 100.0 & 100.0 \\
        \rowcolor{darkteal}
        128  & 100.0 & 100.0 & 100.0 & 100.0 & 100.0 & 100.0 \\
        256  & 100.0 & 100.0 & 100.0 & 100.0 & 100.0 & 100.0 \\
        512  & 100.0 & 100.0 & 100.0 & 100.0 & 100.0 & 100.0 \\
        \bottomrule
    \end{tabular}
    \caption{\textbf{Sampling steps, validity.} Final validity (\%) for the runs of \cref{tab:sampling-steps}, FLM on palindrome ($L=16$). Highlighted: the default $S=128$.}
    \label{tab:sampling-steps-validity}
    \vspace{-1em}
\end{table}

\paragraph{Model size.} Validity is at least $98.9\%$ for every depth and width (\cref{tab:model-size-validity}), so the larger memorization of deeper models in \cref{tab:model-size} is measured at the same validity as that of wider ones.

\begin{table}[H]
    \centering
    \small
    \setlength{\tabcolsep}{4pt}
    \begin{tabular}{r rrrrrr}
        \toprule
        & \multicolumn{6}{c}{Training-set size $|\mathcal{D}|$} \\
        \cmidrule(lr){2-7}
        & 1000 & 2000 & 4000 & 6000 & 8000 & 10000 \\
        \midrule
        \multicolumn{7}{l}{\emph{Depth (width $512$)}} \\
        4  & 100.0 &  99.9 & 100.0 & 100.0 & 100.0 & 100.0 \\
        \rowcolor{darkteal}
        8  & 100.0 & 100.0 & 100.0 & 100.0 & 100.0 & 100.0 \\
        16 & 100.0 & 100.0 & 100.0 & 100.0 &  98.9 & 100.0 \\
        \midrule
        \multicolumn{7}{l}{\emph{Width (depth $8$)}} \\
        256  & 100.0 &  99.9 & 100.0 & 100.0 & 100.0 & 100.0 \\
        \rowcolor{darkteal}
        512  & 100.0 & 100.0 & 100.0 & 100.0 & 100.0 & 100.0 \\
        1024 & 100.0 & 100.0 & 100.0 & 100.0 & 100.0 & 100.0 \\
        \bottomrule
    \end{tabular}
    \caption{\textbf{Model size, validity.} Final validity (\%) for the runs of \cref{tab:model-size}, FLM on palindrome ($L=16$). Top: depth at width $512$. Bottom: width at $8$ blocks. Highlighted: the default $8\times512$ model.}
    \label{tab:model-size-validity}
    \vspace{-1em}
\end{table}

\section{One-Step Generalization}
\label{sec:app:one-step}

This section gives the details behind \cref{sec:results:closed_form}, using sequences of length $10$ throughout, as in the main text. We first verify numerically the assumptions of \cref{prop:optimal_flow_map}. We then study why \flmx\ generalizes, comparing the flow map with other mappings from noise to data and with the flow map of the full support. Finally, we report the coverage of all three models, how many integration steps the targets of \flmx\ need, and how far its invalid samples lie from the support.


\subsection{Assumptions of \texorpdfstring{\cref{prop:optimal_flow_map}}{Proposition 4.3}}
\label{sec:app:assumptions}

We check both assumptions on the $1{,}024$ fixed noise samples of \cref{tab:integration-steps}, integrating \cref{eq:closed_form_ttd} with $1{,}024$ Euler steps up to $t=0.999$. \Cref{tab:assumptions} reports the smallest gap between the two largest inner products $\inner{x_t}{x^{(i)}}$. If $x_t$ has reached a training point, this gap equals the number of tokens in which that point differs from its closest other training point, which is at least $2$ on all three distributions. The gaps match this, so every trajectory converges to a training point with a unique maximizer. We note that noise on the boundary between two cells violates this uniqueness, but has probability zero.

\begin{table}[H]
    \centering
    \small
    \setlength{\tabcolsep}{6pt}
    \begin{tabular}{rccc}
        \toprule
        $|\mathcal{D}|$ & Palindrome & Permutation & Dyck-$K$ \\
        \midrule
        $10^2$ & 3.99 & 3.99 & 3.99 \\
        $10^3$ & 1.99 & 2.00 & 1.99 \\
        $10^4$ & 1.99 & 1.99 & 1.99 \\
        $10^5$ & 1.99 & 1.99 & 1.99 \\
        \bottomrule
    \end{tabular}
    \caption{\textbf{Assumptions of \cref{prop:optimal_flow_map}.} Smallest gap between the two largest inner products $\inner{x_t}{x^{(i)}}$ at $t=0.999$, over $1{,}024$ noise samples.}
    \label{tab:assumptions}
    \vspace{-1em}
\end{table}

\subsection{Mechanism}
\label{sec:app:mechanism}

\paragraph{Mappings.} \Cref{tab:mappings} compares one-step networks trained on different mappings from noise to the same training points, on palindromes at $|\mathcal{D}|=10^5$, with the network, optimizer and training steps of \flmx. Writing $i^\star(x_0)$ for the index that the optimal flow map assigns to $x_0$, the three alternatives are
\begin{align}
    X^{\text{hash}}(x_0) &= x^{(h(x_0) \bmod |\mathcal{D}|)}, \label{eq:map_hash}\\
    X^{\text{shuf}}(x_0) &= x^{(\sigma(i^\star(x_0)))}, \label{eq:map_shuf}\\
    X^{\text{nn}}(x_0) &= x^{(\arg\max_i \inner{x_0}{x^{(i)}})}. \label{eq:map_nn}
\end{align}
The hashed mapping \cref{eq:map_hash} hashes the sign pattern of the noise, $h(x_0)=\sum_j \kappa_j\,\mathbb{1}[x_{0,j}>0]$ with a fixed random key $\kappa \in \{0, \ldots, 2^{31}-1\}^{LV}$. It is constant on each orthant of $\mathbb{R}^{L\times V}$, and since every orthant has the same Gaussian mass, its targets are close to uniform over $\mathcal{D}$. The shuffled mapping \cref{eq:map_shuf} applies a fixed random permutation $\sigma$ of the training points to the flow map, keeping its cells but scrambling which training point each cell holds. The nearest-neighbour mapping \cref{eq:map_nn} sends each noise sample to its closest training point.

\paragraph{Epiplexity.} We next measure how much structure a network extracts from each mapping by its epiplexity~\citep{finzi2026entropy}. Since every batch draws fresh noise, each training loss $\ell_k$ is the cost of encoding unseen data, and the epiplexity is the area between the loss curve and the final loss $\ell_\infty$, in bits,
\begin{equation}
\label{eq:epiplexity}
    \mathcal{E} = \frac{B L}{\ln 2}\sum_{k} \big(\ell_k - \ell_\infty\big),
\end{equation}
where $B$ is the batch size and $\ell_\infty$ is the mean loss over the last $10$k steps. For reference, the training set contains $2.0$\,Mbit, and a uniform prediction has a loss of $\ln 16 \approx 2.77$ nats per token. The hashed mapping is not learned at all, with a loss at $\ln 16$, zero epiplexity and a single output sequence, so we omit its validity and memorization (\cref{tab:mappings}). The shuffled mapping stays near $\ln 16$, starts to learn only after about $40$k steps, and produces mostly invalid samples. The nearest-neighbour mapping and the flow map reach a much lower loss, absorb a similar amount of structure, and generalize.

\begin{table}[H]
    \centering
    \small
    \setlength{\tabcolsep}{6pt}
    \begin{tabular}{lcccc}
        \toprule
        Mapping & Final loss & Epiplexity (Mbit) & Validity (\%) & Memorization (\%)\\
        \midrule
        Hashed      & 2.773 & 0.0 & -- & -- \\
        Shuffled  & 2.765 & 9.2 & 7.2 & 0.0 \\
        Nearest neighbour  & 0.700 & 12.2 & 88.9 & 1.4 \\
        \rowcolor{darkteal}
        Flow map (\flmx)   & 0.712 & 13.0 & 90.6 & 0.8 \\
        \bottomrule
    \end{tabular}
    \caption{\textbf{Mappings.} One-step networks trained on different mappings between noise and training points, on palindromes at $|\mathcal{D}|=10^5$. Final loss in nats per token, with $\ln 16\approx2.77$ for a uniform prediction.}
    \label{tab:mappings}
\end{table}

\paragraph{Neighbouring cells.} We then test whether neighbouring cells of the learnable mappings hold similar sequences. From each of $1{,}024$ noise samples, we walk along a random direction until the target changes and count the tokens that differ on either side (\cref{tab:neighbouring-cells}). Most boundaries change one or two mirror pairs for the flow map and nearest neighbour, but as many as between two random training points for the shuffled and hashed mappings. The shuffled mapping keeps the cells of the flow map, so only the sequences they hold differ. Neighbouring cells usually differ in two pairs rather than one, as $\mathcal{D}$ covers only $9.5\%$ of palindromes.

\begin{table}[H]
    \centering
    \small
    \setlength{\tabcolsep}{5pt}
    \begin{tabular}{l c ccccc c}
        \toprule
        & & \multicolumn{5}{c}{Mirror pairs changed (\%)} & \\
        \cmidrule(lr){3-7}
        Mapping & Tokens & 1 & 2 & 3 & 4 & 5 & Boundary \\
        \midrule
        Hashed          & 9.4 & 0.0  & 0.1  & 2.3  & 25.3 & 72.3 & 0.15 \\
        Shuffled      & 9.4 & 0.0  & 0.4  & 4.1  & 22.1 & 73.4 & 2.47 \\
        Nearest neighbour      & 4.7 & 14.2 & 42.7 & 35.6 & 7.1  & 0.4  & 2.68 \\
        \rowcolor{darkteal}
        Flow map (\flmx)       & 4.1 & 21.8 & 53.4 & 23.4 & 1.4  & 0.0  & 2.47 \\
        \midrule
        Random pair            & 9.4 & 0.0  & 0.2  & 3.3  & 24.0 & 72.5 & -- \\
        \bottomrule
    \end{tabular}
    \caption{\textbf{Neighbouring cells.} Change in the target across a cell boundary, on palindromes at $|\mathcal{D}|=10^5$. Tokens is the mean number of tokens changed, the middle columns the distribution of mirror pairs changed, and Boundary the median distance to the boundary. Random pair compares two independent training points.}
\label{tab:neighbouring-cells}
\vspace{-1em}
\end{table}

\paragraph{Cell masses.} We note that while the nearest-neighbour mapping is learned well, it is not a suitable generative model in general. Unlike the flow map (\cref{cor:balanced}), its cells need not have equal Gaussian mass, so even a network that fits it exactly would return some training points more often than others. \Cref{tab:nn-cells} shows a minimal example with $L=2$, $V=2$ and three training sequences. Writing $u=x_0[1,1]-x_0[1,2]$ and $w=x_0[2,1]-x_0[2,2]$, the nearest neighbour assigns $(1,2)$ only the quadrant $u>0,\,w<0$, a quarter of the noise, while the flow map gives each sequence a third.

\begin{table}[H]
    \centering
    \small
    \setlength{\tabcolsep}{8pt}
    \begin{tabular}{lccc}
        \toprule
        Training sequence & $(1,1)$ & $(1,2)$ & $(2,2)$ \\
        \midrule
        Nearest neighbour & $3/8$ & $1/4$ & $3/8$ \\
        \rowcolor{darkteal}
        Flow map          & $1/3$ & $1/3$ & $1/3$ \\
        \bottomrule
    \end{tabular}
    \caption{\textbf{Cell masses.} Gaussian mass of the noise assigned to each training sequence, for $L=2$ and $V=2$.}
\label{tab:nn-cells}
\vspace{-1em}
\end{table}

\paragraph{Full-support optimal flow map.} Finally, we test the hypothesis of \cref{sec:results:closed_form} that \flmx\ does not learn its own target, but the optimal flow map it would have if every valid sequence were in the training set, which we call the full-support map. We compute it by integrating \cref{eq:closed_form_ttd} against all of $\mathcal{S}$, and on palindromes it matches the closed form of \cref{prop:palindrome} on every noise sample. On fresh noise, the valid outputs of \flmx\ almost always match the full-support map and almost never its own target, including where the two maps differ (\cref{tab:full-support}), which supports the hypothesis.

\begin{table}[H]
    \centering
    \small
    \setlength{\tabcolsep}{6pt}
    \begin{tabular}{l ccc}
        \toprule
        & Palindrome & Permutation & Dyck-$K$ \\
        \midrule
        Valid samples                         & 928  & 121  & 405  \\
        \midrule
        \multicolumn{4}{l}{\emph{All valid samples}} \\
        \rowcolor{darkteal}
        Full-support map                      & 90.9 & 98.3 & 94.3 \\
        Training-set map                      & 10.1 & 3.3  & 5.9  \\
        \midrule
        \multicolumn{4}{l}{\emph{Where the two maps differ}} \\
        \rowcolor{darkteal}
        Full-support map                      & 90.7 & 98.3 & 94.2 \\
        Training-set map                      & 1.1  & 0.0  & 0.0  \\
        \bottomrule
    \end{tabular}
    \caption{\textbf{\flmx\ implements the full-support map.} Fraction (\%) of valid samples of \flmx\ at $|\mathcal{D}|=10^5$ that exactly match the optimal flow map of $\mathcal{S}$ (highlighted) or of $\mathcal{D}$, its own target.}
    \label{tab:full-support}
\end{table}

\newpage
\subsection{Coverage}
\label{sec:app:coverage}

\Cref{tab:coverage} gives the numbers behind \cref{fig:coverage}. We draw $n=10^5$ valid samples from each model at $|\mathcal{D}|=10^5$ and estimate the effective support from the number of duplicate pairs as $n^2/(2\times\text{duplicate pairs})$, following the birthday-paradox test~\citep{arora2017gans}. A model concentrated on a subset of $\mathcal{S}$ produces more duplicates and thus a smaller effective support. As a reference, we also draw $n$ samples uniformly from $\mathcal{S}$, over $10$ seeds. \flm\ and \flmd\ match uniform sampling, and \flmx\ reaches $95\%$ to $98\%$ of $|\mathcal{S}|$.

\begin{table}[H]
    \centering
    \small
    \setlength{\tabcolsep}{6pt}
    \begin{tabular}{l ccc}
        \toprule
        & Duplicate pairs & Effective support & Memorization (\%) \\
        \midrule
        \multicolumn{4}{l}{\emph{Palindrome} ($L=10$, $V=16$, $|\mathcal{S}|=1.05$M)} \\
        Uniform & $4{,}731 \pm 84$ & $1.06$M $\pm\,0.02$M & 0.0 \\
        \flm    & $4{,}830$ & $1.04$M & 0.1 \\
        \flmd   & $4{,}875$ & $1.03$M & 0.2 \\
        \rowcolor{darkteal}
        \flmx   & $4{,}932$ & $1.01$M & 0.3 \\
        \midrule
        \multicolumn{4}{l}{\emph{Permutation} ($v=10$, $|\mathcal{S}|=3.63$M)} \\
        Uniform & $1{,}374 \pm 37$ & $3.64$M $\pm\,0.10$M & 0.0 \\
        \flm    & $1{,}296$ & $3.86$M & 0.0 \\
        \flmd   & $1{,}276$ & $3.92$M & 0.0 \\
        \rowcolor{darkteal}
        \flmx   & $1{,}403$ & $3.56$M & 0.1 \\
        \midrule
        \multicolumn{4}{l}{\emph{Dyck-$K$} ($L=10$, $K=8$, $|\mathcal{S}|=1.38$M)} \\
        Uniform & $3{,}614 \pm 56$ & $1.38$M $\pm\,0.02$M & 0.0 \\
        \flm    & $3{,}539$ & $1.41$M & 0.1 \\
        \flmd   & $3{,}535$ & $1.41$M & 0.2 \\
        \rowcolor{darkteal}
        \flmx   & $3{,}822$ & $1.31$M & 0.5 \\
        \bottomrule
    \end{tabular}
    \caption{\textbf{Coverage.} Duplicate pairs and effective support among $10^5$ valid samples at $|\mathcal{D}|=10^5$, against $10^5$ uniform samples from $\mathcal{S}$ (mean $\pm$ std over $10$ seeds). Highlighted: \flmx.}
    \label{tab:coverage}
    \vspace{-1em}
\end{table}

\subsection{Integration Steps}
\label{sec:app:integration-steps}

\flmx\ is trained on targets computed by integrating \cref{eq:closed_form_ttd} with $N$ Euler steps. \Cref{tab:integration-steps} gives the data behind \cref{fig:integration-steps} on all three distributions, the fraction of $1{,}024$ fixed noise samples whose target matches the $N=1{,}024$ reference. A single step sends every sample to the data mean and almost never matches, while $N=8$ matches on at least $95\%$ of samples in every setting.

\begin{table}[H]
    \centering
    \small
    \setlength{\tabcolsep}{4pt}
    \begin{tabular}{l r rrr>{\columncolor{darkteal}}rrrrrrr}
        \toprule
        & & \multicolumn{10}{c}{Integration steps $N$} \\
        \cmidrule(lr){3-12}
        & $|\mathcal{D}|$ & 1 & 2 & 4 & 8 & 16 & 32 & 64 & 128 & 256 & 512 \\
        \midrule
        \multirow{4}{*}{Palindrome}
        & $10^2$ & 0.9 & 96.8 & 97.8 & 98.5 & 99.4 & 99.7 & 100.0 & 100.0 & 100.0 & 100.0 \\
        & $10^3$ & 0.5 & 91.9 & 97.4 & 99.1 & 99.5 & 99.6 &  99.8 &  99.9 & 100.0 & 100.0 \\
        & $10^4$ & 0.1 & 83.8 & 96.6 & 98.1 & 99.1 & 99.2 &  99.6 &  99.9 &  99.9 &  99.9 \\
        & $10^5$ & 3.3 & 81.5 & 93.2 & 97.2 & 98.3 & 99.2 &  99.6 &  99.9 & 100.0 & 100.0 \\
        \midrule
        \multirow{4}{*}{Permutation}
        & $10^2$ & 0.4 & 96.4 & 97.6 & 99.1 & 99.8 & 99.9 & 100.0 & 100.0 & 100.0 & 100.0 \\
        & $10^3$ & 0.0 & 94.2 & 98.4 & 99.4 & 99.8 & 99.8 &  99.8 & 100.0 & 100.0 & 100.0 \\
        & $10^4$ & 0.2 & 86.1 & 97.4 & 99.1 & 99.6 & 99.8 &  99.8 &  99.9 & 100.0 & 100.0 \\
        & $10^5$ & 4.2 & 73.8 & 95.6 & 97.2 & 98.8 & 99.5 &  99.9 &  99.9 &  99.9 & 100.0 \\
        \midrule
        \multirow{4}{*}{Dyck-$K$}
        & $10^2$ & 1.2 & 96.1 & 97.9 & 99.1 & 99.4 & 99.6 &  99.8 &  99.8 & 100.0 & 100.0 \\
        & $10^3$ & 0.0 & 90.3 & 97.0 & 98.1 & 98.9 & 99.4 &  99.6 &  99.9 & 100.0 & 100.0 \\
        & $10^4$ & 0.2 & 78.5 & 95.1 & 97.6 & 98.7 & 99.3 &  99.9 &  99.9 & 100.0 & 100.0 \\
        & $10^5$ & 0.1 & 61.0 & 91.7 & 95.8 & 97.5 & 98.5 &  99.3 &  99.6 &  99.9 & 100.0 \\
        \bottomrule
    \end{tabular}
    \caption{\textbf{Integration steps.} Fraction (\%) of $1{,}024$ fixed noise samples whose target $X^\star_{0,1}$ under $N$ Euler steps matches the $N=1{,}024$ reference. Highlighted: $N=8$, used in training.}
    \label{tab:integration-steps}
    \vspace{-1em}
\end{table}

\paragraph{Target accuracy.} Furthermore, a more accurate target does not change the result. We train \flmx\ with targets from $N=4$, $8$ and $16$ Euler steps on palindromes at $|\mathcal{D}|=10^5$, where target error is largest (\cref{tab:target-steps}). A less accurate target is still a training point, so integration error only changes which training point a noise sample is assigned to, and memorization stays at most $1\%$ for every $N$.

\begin{table}[H]
    \centering
    \small
    \setlength{\tabcolsep}{6pt}
        \begin{tabular}{rccc}
        \toprule
        $N$ & Target agreement (\%) & Validity (\%) & Memorization (\%) \\
        \midrule
        4  & 93.2 & 95.7 & 0.3 \\
        \rowcolor{darkteal}
        8  & 97.2 & 90.6 & 0.8 \\
        16 & 98.3 & 96.3 & 0.7 \\
        \bottomrule
    \end{tabular}
    \caption{\textbf{Target accuracy.} \flmx\ on palindromes at $|\mathcal{D}|=10^5$, trained on targets from $N$ Euler steps. Agreement is with the $N=1{,}024$ target. Highlighted: the default $N=8$.}
    \label{tab:target-steps}
    \vspace{-1em}
\end{table}

\subsection{Invalid Samples}
\label{sec:app:low-validity}

For each invalid sample of \flmx\ at $|\mathcal{D}|=10^5$, we find the Hamming distance to the closest valid sequence by exhaustive search over $\mathcal{S}$ (\cref{tab:violations}). Most invalid samples are a single token away from a valid sequence, $90\%$ on palindromes, $71\%$ on permutations and $83\%$ on Dyck words, so \flmx\ fails by near misses.

\begin{table}[H]
    \centering
    \small
    \setlength{\tabcolsep}{5pt}
    \begin{tabular}{l r >{\columncolor{darkteal}}r rrr}
        \toprule
        & & \multicolumn{4}{c}{Distance to $\mathcal{S}$ (\% of invalid samples)} \\
        \cmidrule(lr){3-6}
        & Invalid & 1 & 2 & 3 & $\ge4$ \\
        \midrule
        Palindrome   & 96 & 89.6 & 10.4 & 0.0 & 0.0 \\
        Permutation  & 903 & 70.5 & 28.7 & 0.7 & 0.1 \\
        Dyck-$K$     & 619 & 82.6 & 17.0 & 0.5 & 0.0 \\
        \bottomrule
    \end{tabular}
    \caption{\textbf{Distance to the support.} Hamming distance from each invalid sample of \flmx\ at $|\mathcal{D}|=10^5$ to the closest valid sequence, out of $1{,}024$ samples per distribution. Highlighted: a single token.}
    \label{tab:violations}
    \vspace{-1em}
\end{table}

\section{Comparison Across Paradigms}
\label{sec:app:paradigms}

This section gives the details behind \cref{sec:results:paradigms}. We first check that the ordering of thresholds is not an artifact of the sampler of masked diffusion or the learning rate of autoregression, and report the full numbers and the valid and novel samples. We then detail the two results that link this ordering to data augmentation, the training-set and full-support optima and the fixed-noise sweep.

\subsection{Paradigm Thresholds}
\label{sec:app:thresholds}

\paragraph{MDLM samplers.} Our MDLM sampler unmasks one uniformly chosen position per step, so it takes exactly $L=16$ steps and avoids the factorization error of unmasking several tokens at once. We also sample the same checkpoints with the standard ancestral sampler at up to $128$ steps (\cref{tab:mdlm-samplers}). MDLM stops memorizing by $|\mathcal{D}|=10^5$ under every sampler, and more ancestral steps raise validity, though it stays below that of the uniform sampler.

\begin{table}[H]
    \centering
    \small
    \setlength{\tabcolsep}{4pt}
    \begin{tabular}{l ccccc}
        \toprule
        & \multicolumn{5}{c}{Training-set size $|\mathcal{D}|$} \\
        \cmidrule(lr){2-6}
        Sampler & $10^2$ & $10^3$ & $10^4$ & $10^5$ & $10^6$ \\
        \midrule
        \rowcolor{darkteal}
        Uniform, $S=16$    & 100.0 / 99.8 & 99.8 / 93.6 & 100.0 / 49.3 & 100.0 / 0.0 & 100.0 / 0.0 \\
        Ancestral, $S=16$  & 63.8 / 69.2 & 85.8 / 53.5 & 79.8 / 28.9 & 63.9 / 0.0 & 63.8 / 0.0 \\
        Ancestral, $S=128$ & 94.8 / 96.9 & 98.2 / 88.4 & 97.9 / 45.9 & 94.4 / 0.0 & 94.4 / 0.0 \\
        \bottomrule
    \end{tabular}
    \caption{\textbf{MDLM samplers.} Validity / memorization (\%) for MDLM on palindromes ($L=16$) under the uniform-order sampler and the ancestral sampler with $S$ steps. Highlighted: the sampler used throughout.}
    \label{tab:mdlm-samplers}
    \vspace{-1em}
\end{table}

\newpage
\paragraph{Full numbers.} \Cref{tab:paradigm-full} lists the validity and memorization behind \cref{fig:paradigm-sweep}. Validity stays close to $100\%$ for autoregression at every size, and drops for masked diffusion and flow matching only around their transitions, most strongly on Dyck words. For flow matching, this is the intermediate phase of \cref{fig:training-steps-dyck-validity}.

\begin{table}[H]
    \centering
    \small
    \setlength{\tabcolsep}{5pt}
    \begin{tabular}{l r rrr rrr}
        \toprule
        & & \multicolumn{3}{c}{Validity} & \multicolumn{3}{c}{Memorization} \\
        \cmidrule(lr){3-5} \cmidrule(lr){6-8}
        & $|\mathcal{D}|$ & AR & MDLM & FLM & AR & MDLM & FLM \\
        \midrule
        \multirow{5}{*}{Palindrome}
        & $10^2$ & 100.0 & 100.0 & 100.0 &  99.9 &  99.8 & 100.0 \\
        & $10^3$ & 100.0 &  99.8 & 100.0 & 100.0 &  93.6 & 100.0 \\
        & $10^4$ & 100.0 & 100.0 & 100.0 &  99.9 &  49.3 &   0.1 \\
        & $10^5$ & 100.0 & 100.0 & 100.0 &  95.2 &   0.0 &   0.0 \\
        \rowcolor{darkteal}
        \cellcolor{white} & $10^6$ & 100.0 & 100.0 & 100.0 &   0.1 &   0.0 &   0.0 \\
        \midrule
        \multirow{5}{*}{Permutation}
        & $10^2$ & 100.0 &  99.3 & 100.0 & 100.0 & 100.0 & 100.0 \\
        & $10^3$ & 100.0 &  85.7 & 100.0 & 100.0 & 100.0 & 100.0 \\
        & $10^4$ & 100.0 &  80.5 & 100.0 &  99.8 &   1.9 &   0.0 \\
        & $10^5$ &  99.9 &  99.9 &  99.9 &  98.9 &   0.0 &   0.0 \\
        \rowcolor{darkteal}
        \cellcolor{white} & $10^6$ &  99.5 &  99.9 & 100.0 &   0.0 &   0.0 &   0.0 \\
        \midrule
        \multirow{5}{*}{Dyck-$K$}
        & $10^2$ & 100.0 &  99.5 & 100.0 & 100.0 & 100.0 & 100.0 \\
        & $10^3$ & 100.0 &  88.7 & 100.0 &  99.9 &  99.9 & 100.0 \\
        & $10^4$ & 100.0 &  52.0 &  87.7 & 100.0 &  37.0 &   0.8 \\
        & $10^5$ & 100.0 &  99.9 &  99.7 &  99.7 &   0.0 &   0.0 \\
        \rowcolor{darkteal}
        \cellcolor{white} & $10^6$ &  99.5 &  99.9 &  99.8 &   0.0 &   0.0 &   0.0 \\
        \bottomrule
    \end{tabular}
    \caption{\textbf{Paradigm comparison, full numbers.} Final validity and memorization (\%) against training-set size $|\mathcal{D}|$ for AR, MDLM and FLM on the three distributions, at the settings of \cref{sec:app:hparams}.}
    \label{tab:paradigm-full}
    \vspace{-1em}
\end{table}

\label{sec:app:ar-tuning}
\paragraph{AR learning rate.} Furthermore, since gaps measured at a shared learning rate can be artifacts of that choice~\citep{rothermel2021don}, we sweep the learning rate of autoregression on palindromes at $|\mathcal{D}|=10^5$ (\cref{tab:ar-tuning}). Larger learning rates lower its memorization until training diverges, but none brings it to the zero memorization that masked diffusion and flow matching reach at this size.

\begin{table}[H]
    \centering
    \small
    \setlength{\tabcolsep}{6pt}
    \begin{tabular}{lcc}
        \toprule
        Learning rate & Validity & Memorization \\
        \midrule
        $10^{-4}$          & 100.0 & 99.2 \\
        \rowcolor{darkteal}
        $3\times10^{-4}$   & 100.0 & 95.2 \\
        $10^{-3}$          & 100.0 & 76.8 \\
        $3\times10^{-3}$   & 0.0   & --   \\
        \bottomrule
    \end{tabular}
    \caption{\textbf{AR learning-rate sweep.} Final validity and memorization (\%) for AR on palindrome ($L=16$) at $|\mathcal{D}|=10^5$. Highlighted: the shared learning rate of \cref{fig:paradigm-sweep}. The largest learning rate diverges.}
    \label{tab:ar-tuning}
    \vspace{-1em}
\end{table}

\paragraph{Valid-and-novel samples.} Finally, since memorization is measured only among valid samples, we also count the samples that are both valid and novel, validity $\times$ ($1-$ memorization), at $|\mathcal{D}|=10^4$ (\cref{tab:palindromes}). Flow matching produces the largest fraction on every distribution, while autoregression produces almost none, so the ordering of the three paradigms holds under this metric as well.

\begin{table}[H]
    \centering
    \small
    \setlength{\tabcolsep}{4pt}
    \begin{tabular}{l ccc}
        \toprule
        & Palindrome & Permutation & Dyck-$K$ \\
        \midrule
        AR   & 100.0 / 99.9 (0.1) & 100.0 / 99.8 (0.2) & 100.0 / 100.0 (0.0) \\
        MDLM & 100.0 / 49.3 (50.7) & 80.5 / 1.9 (78.9) & 52.0 / 37.0 (32.7) \\
        \rowcolor{darkteal}
        \flm & 100.0 / 0.1 (99.9) & 100.0 / 0.0 (100.0) & 87.7 / 0.8 (87.0) \\
        \bottomrule
    \end{tabular}
    \caption{\textbf{Valid-and-novel samples.} Validity / memorization (valid and novel) (\%) at $|\mathcal{D}|=10^4$.}
    \label{tab:palindromes}
    \vspace{-1em}
\end{table}

\newpage
\subsection{Data Augmentation}
\label{sec:app:augmentation}

\begin{figure}[H]
    \centering
    \includegraphics[width=\linewidth]{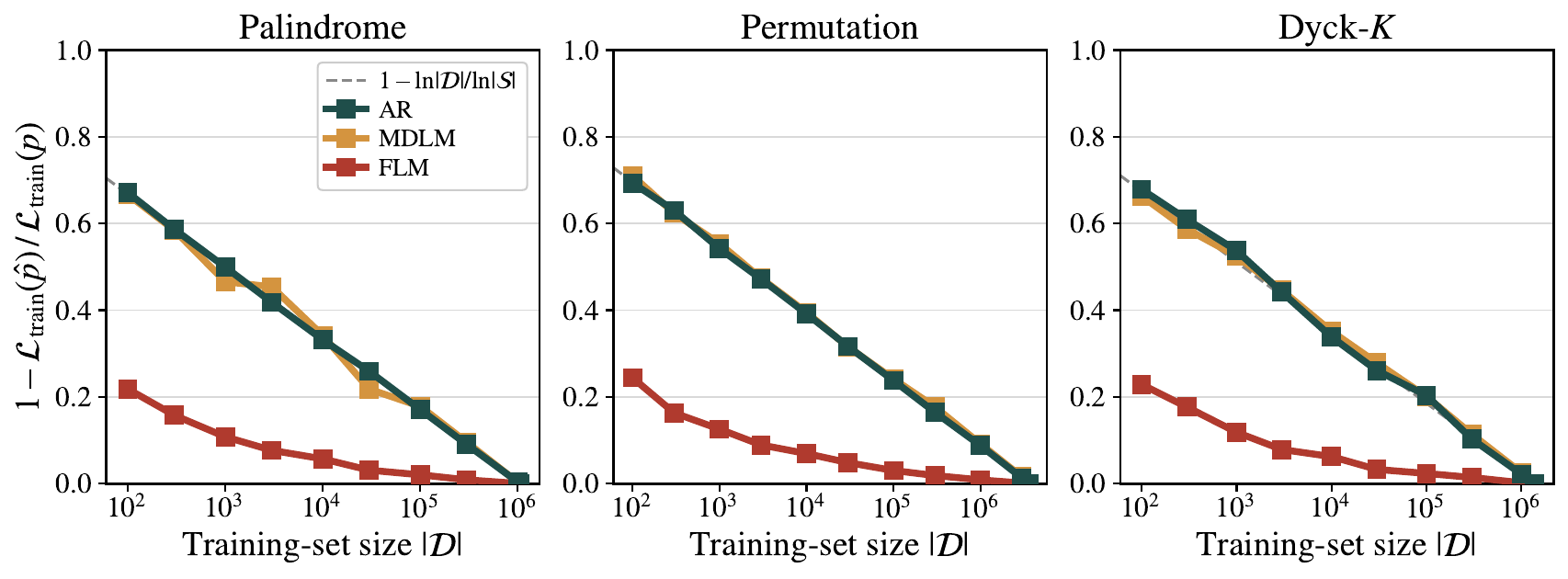}
    \caption{\textbf{Training-set and full-support optima.} Fraction by which the predictor that is optimal for $\mathcal{D}$ lowers the training loss relative to the one that is optimal for $\mathcal{S}$, for sequences of length $10$. Autoregression and masked diffusion coincide with $1-\ln|\mathcal{D}|/\ln|\mathcal{S}|$ (dashed), and all three reach zero at $|\mathcal{S}|$.}
    \label{fig:memorization-gain}
\end{figure}

\paragraph{Training-set and full-support optima.} For each paradigm, we compare the predictor $\hat p$ that is optimal for $\mathcal{D}$ with the predictor $p$ that is optimal for $\mathcal{S}$, both available in closed form, by the fraction $r=1-\mathcal{L}_{\text{train}}(\hat p)/\mathcal{L}_{\text{train}}(p)$ by which $\hat p$ lowers the training loss. We use sequences of length $10$, where $\mathcal{S}$ can be enumerated (\cref{fig:memorization-gain}). For autoregression and masked diffusion, both optima are exact likelihoods, so $r=1-\ln|\mathcal{D}|/\ln|\mathcal{S}|$, which reaches zero only at $|\mathcal{S}|$. For flow matching, $r$ is several times smaller and close to zero well before $|\mathcal{S}|$, so its training-set optimum lies much closer to the full-support optimum.

\paragraph{Fixed noise.} We give the full sweep over the number $M$ of fixed noise vectors per training sequence, with \flm\ trained and sampled on the same vectors on palindromes at $|\mathcal{D}|=4{,}000$ (\cref{tab:fixed-noise}). We also report pair recall, the fraction of samples that return the training sequence paired with their stored vector. For small $M$, pair recall stays close to $100\%$, so the model has learned a lookup of the stored pairs. Beyond $M=64$ the lookup breaks down, and memorization first drops and then rises back toward that of standard training as denser noise lets the model learn the optimal denoiser better.

\begin{table}[H]
    \centering
    \small
    \setlength{\tabcolsep}{8pt}
    \begin{tabular}{l r ccc}
        \toprule
        $M$ & Pairs & Validity (\%) & Memorization (\%) & Pair recall (\%) \\
        \midrule
        1                    & 4k   & 100.0 & 100.0 & 100.0 \\
        16                   & 64k  & 100.0 & 100.0 & 100.0 \\
        32                   & 128k & 100.0 & 100.0 & 100.0 \\
        64                   & 256k & 100.0 & 99.5  & 99.5 \\
        128                  & 512k & 100.0 & 19.8  & 19.4 \\
        256                  & 1M   & 100.0 & 8.1   & 0.0 \\
        4096                 & 16M  & 100.0 & 41.8  & 0.0 \\
        $\infty$ (standard)  & --   & 100.0 & 46.0  & -- \\
        \bottomrule
    \end{tabular}
    \caption{\textbf{Fixed noise.} Validity, memorization and pair recall (\%) for \flm\ trained and sampled with $M$ fixed noise vectors per training sequence. Pairs is the number of stored vectors, $4{,}000\times M$. Standard training sees $25{,}600$ fresh noise vectors per sequence and samples from fresh noise. Highlighted: the rows of \cref{tab:fixed-noise-main}.}
    \label{tab:fixed-noise}
\end{table}

\newpage
\section{Qualitative Samples}
\label{sec:app:samples}

\begin{figure}[!htbp]
    \centering
    \begin{subfigure}[t]{0.48\textwidth}
        \centering
        \includegraphics[width=\linewidth]{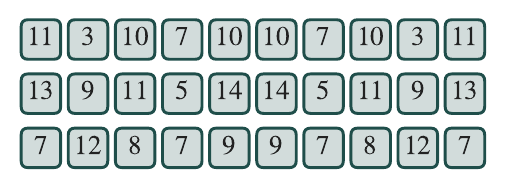}
        \caption{Palindrome, valid.}
        \label{fig:samples:pal-valid}
    \end{subfigure}
    \hfill
    \begin{subfigure}[t]{0.48\textwidth}
        \centering
        \includegraphics[width=\linewidth]{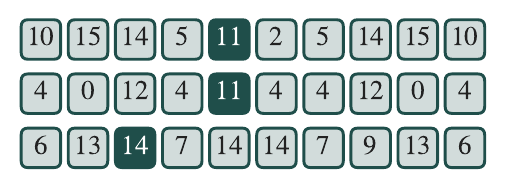}
        \caption{Palindrome, invalid.}
        \label{fig:samples:pal-invalid}
    \end{subfigure}

    \vspace{0.8em}
    \begin{subfigure}[t]{0.48\textwidth}
        \centering
        \includegraphics[width=\linewidth]{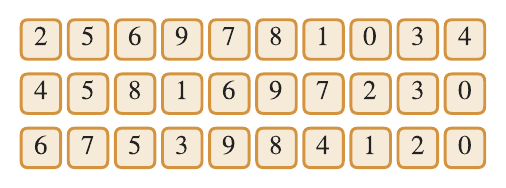}
        \caption{Permutation, valid.}
        \label{fig:samples:perm-valid}
    \end{subfigure}
    \hfill
    \begin{subfigure}[t]{0.48\textwidth}
        \centering
        \includegraphics[width=\linewidth]{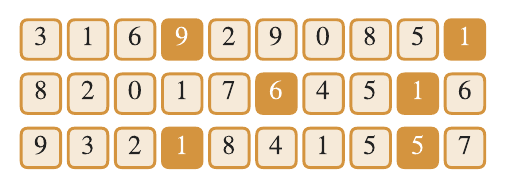}
        \caption{Permutation, invalid.}
        \label{fig:samples:perm-invalid}
    \end{subfigure}

    \vspace{0.8em}
    \begin{subfigure}[t]{0.48\textwidth}
        \centering
        \includegraphics[width=\linewidth]{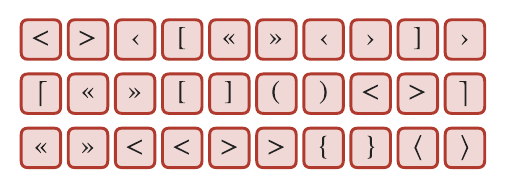}
        \caption{Dyck-$K$, valid.}
        \label{fig:samples:dyck-valid}
    \end{subfigure}
    \hfill
    \begin{subfigure}[t]{0.48\textwidth}
        \centering
        \includegraphics[width=\linewidth]{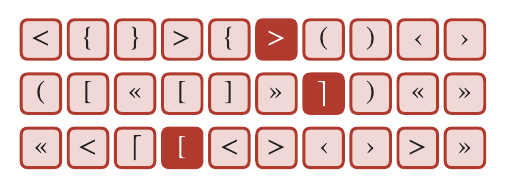}
        \caption{Dyck-$K$, invalid.}
        \label{fig:samples:dyck-invalid}
    \end{subfigure}
    \caption{
        \textbf{One-step samples from \flmx.}
        Samples generated in a single evaluation by \flmx\ at $|\mathcal{D}|=10^5$ on palindrome ($L=10$, $V=16$), permutation ($v=10$) and Dyck-$K$ ($L=10$, $K=8$). All valid samples shown are novel. In the invalid samples, the filled tokens are those that differ from the closest valid sequence.
    }
    \label{fig:samples}
\end{figure}

\Cref{fig:samples} shows samples from \flmx\ on all three distributions. All valid samples shown are novel, and most invalid ones differ from a valid sequence in a single token.

